\documentclass{article} 
\usepackage{iclr2027_conference,times}

\usepackage{amsmath,amsfonts,bm}

\def\eqref#1{equation~\ref{#1}}
\def\Eqref#1{Equation~\ref{#1}}

\def\1{\bm{1}}

\DeclareMathAlphabet{\mathsfit}{\encodingdefault}{\sfdefault}{m}{sl}
\SetMathAlphabet{\mathsfit}{bold}{\encodingdefault}{\sfdefault}{bx}{n}

\newcommand{\R}{\mathbb{R}}

\usepackage{hyperref}
\usepackage{url}
\usepackage{amssymb}
\usepackage{arydshln} 
\usepackage{xcolor}
\usepackage{pifont}
\usepackage{arydshln}
\usepackage{multirow}
\usepackage{graphicx}

\usepackage{algorithm}
\usepackage{algpseudocode}
\usepackage{float}
\usepackage{booktabs}
\usepackage{caption}

\title{MORS: \textbf{M}etric-\textbf{OR}thogonal \textbf{S}parse Factorization for Loss-Aware LLM Compression}

\author{
Denis Makhov$^{1,2*}$,
Magauiya Zhussip$^{1,2}$,
Stamatis Lefkimmiatis$^{1,2}$ \\
$^{1}$MWS AI, 
$^{2}$ITMO University \\
$^{*}$Corresponding author: \texttt{makhovds@gmail.com}
}

\iclrfinalcopy 
\begin{document}

\maketitle

\begin{abstract}

Sparse dictionary learning has shown advantages over SVD-based compression by providing a more flexible weight representation, yet loss-aware formulations have remained largely confined to low-rank methods.
We introduce \textbf{MORS}, a loss-aware sparse dictionary learning framework that incorporates second-order information from a Kronecker-factored empirical Fisher approximation into both the factorization objective and compression allocation. MORS optimizes the factorization directly in the original weight domain while constraining the dictionary to be orthogonal under the activation-side curvature metric. The general formulation supports full output-side curvature, while a diagonal surrogate decouples sparse support selection and admits efficient closed-form updates.
Across diverse model families and compression ratios, MORS consistently outperforms strong SVD-based baselines, establishing loss-aware sparse dictionary compression as a competitive alternative to low-rank factorization.
\end{abstract}

\section{Introduction}
\label{sec:introduction}

Low-rank matrix factorization has become a predominant paradigm for structured post-training compression of large language models (LLMs). Most approaches build on singular value decomposition (SVD), replacing large projection matrices with compact low-rank factors and progressively improving the approximation using calibration data, activation statistics, and non-uniform rank allocation~\citep{chen2021drone,yuan2023asvd,wang2025svdllm,wang2025svdllmv2}. Despite its effectiveness, a rank-$r$ approximation necessarily represents all reconstructed columns within the same $r$-dimensional subspace, which can become restrictive at high compression ratios.

Sparse dictionary learning provides a more flexible alternative. Instead of constraining the entire matrix to a single low-dimensional subspace, it allows each weight column to select a sparse subset of atoms from a larger dictionary, effectively forming a union of subspaces. CoSpaDi demonstrated the potential of this representation for post-training LLM compression~\citep{makhov2026cospadi}, while COMPOT showed that imposing dictionary orthogonality enables efficient hard-thresholding and Procrustes updates and further improves the compression--quality trade-off~\citep{makhov2026compot}. These results establish sparse dictionary learning as a competitive alternative to conventional low-rank factorization.

However, both low-rank and dictionary-based post-training methods have predominantly been designed to reproduce the pretrained weights or layer activations. Reconstruction quality is only a proxy for the ultimate objective: preserving the model loss. Recent loss-aware SVD methods address this mismatch by incorporating Fisher or curvature information into low-rank decomposition and rank allocation~\citep{hsu2022fwsvd,chekalina2026mff,thoma2026lems,wang2026laser}. This raises a natural question: can the same loss-aware principle be transferred to the more expressive sparse dictionary representation?

We answer this question with \textbf{MORS} (\textbf{M}etric-\textbf{OR}thogonal \textbf{S}parse Factorization), a loss-aware sparse dictionary learning framework based on a Kronecker-factored approximation of the empirical Fisher. MORS brings second-order loss sensitivity into the sparse factorization while preserving the efficient alternating structure of orthogonal dictionary learning. We also revisit dynamic compression allocation. Existing dictionary-based allocation relies on an SVD-derived spectral proxy despite ultimately deploying a sparse dictionary representation~\citep{makhov2026compot}. MORS instead evaluates candidate sparse representations directly under the loss-aware metric, aligning the criterion used for global allocation with the representation used for compression.

Overall, the contributions of this work are threefold: \textbf{(a)} we introduce a computationally efficient \textit{loss-aware sparse dictionary compression} strategy, which combines the representational flexibility of sparse dictionaries with second-order loss information derived from a Kronecker-factored empirical Fisher approximation, together with an efficient alternating optimization procedure; \textbf{(b)} we propose a \textit{representation-aware dynamic allocation strategy} that evaluates candidate sparse factorizations according to their predicted impact on the model loss and allocates the compression budget accordingly; and \textbf{(c)} through extensive experiments across model families and compression ratios, we demonstrate that MORS consistently improves compression quality not only for text-only LLMs, but also for vision--language and speech models.

\section{Related Work}
\label{sec:related_work}

\paragraph{SVD-based model compression.}
Low-rank compression has progressively moved from weight reconstruction toward objectives that better reflect model behavior. Standard truncated SVD provides the optimal rank-constrained approximation under the Frobenius norm, while data-aware methods incorporate calibration activations. DRONE directly minimizes linear-layer output reconstruction under a rank constraint~\citep{chen2021drone}; ASVD rescales weight channels according to activation statistics~\citep{yuan2023asvd}; and SVD-LLM uses activation second moments to derive a whitening transformation whose truncation error corresponds to layer-output reconstruction~\citep{wang2025svdllm}. SVD-LLM V2 further improves the truncation criterion and introduces non-uniform compression ratios~\citep{wang2025svdllmv2}. A complementary line explicitly incorporates task-loss sensitivity. FWSVD weights approximation errors using empirical Fisher information~\citep{hsu2022fwsvd}, while recent GFWSVD, KFAC-SVD, and LASER use richer Fisher or Kronecker-factored curvature approximations for loss-aware decomposition~\citep{chekalina2026mff,thoma2026lems,wang2026laser}. These methods progressively improve the metric used to construct a low-rank approximation, but all remain constrained to a rank-$r$ representation in which the reconstructed columns share the column space of the left factor.

\paragraph{Sparse dictionary compression.}
Sparse dictionary learning provides a more flexible representation by expressing each weight vector using only a subset of atoms from a learned dictionary. Classical methods such as K-SVD alternate sparse coding with dictionary updates~\citep{aharon2006ksvd}, while orthogonal dictionary learning shows that imposing additional structure can substantially simplify optimization~\citep{bao2013orthogonal}. CoSpaDi applies sparse dictionary learning directly to post-training LLM compression and uses calibration activations to optimize layer-output reconstruction, allowing different weight columns to select different subsets of dictionary atoms~\citep{makhov2026cospadi}. COMPOT further imposes orthogonality in the activation-aware space, reducing sparse coding to hard thresholding and the dictionary update to an orthogonal Procrustes problem~\citep{makhov2026compot}. Thus, sparse dictionary methods have followed the same transition from weight-only to activation-aware reconstruction as low-rank compression, but have not yet incorporated the richer loss-aware objectives recently developed for SVD. MORS closes this gap by optimizing sparse dictionary factors under a second-order loss metric while retaining efficient metric-orthogonal updates.

\paragraph{Dynamic compression allocation.}
A separate challenge is distributing a global compression budget across heterogeneous projection matrices. Early approaches estimate layer sensitivity directly, as in ASVD's calibration-based rank search~\citep{yuan2023asvd}, while later methods increasingly derive allocation criteria from the compressed representation or loss geometry. SVD-LLM V2 uses a truncation-loss model and LEMS fits a calibrated layer-wise error surrogate for global rank allocation~\citep{wang2025svdllmv2,thoma2026lems}. LASER derives allocation from curvature information~\citep{wang2026laser}, Swift-SVD combines local reconstruction error with end-to-end layer importance~\citep{qi2026swiftsvd}, ZS-SVD globally selects whitened singular components using first-order loss estimates~\citep{abbasi2026zerosum}, and LACE-SVD additionally models cumulative compression-error propagation through the residual stream~\citep{liu2026lacesvd}. For sparse dictionary compression, COMPOT allocates layer-wise budgets from the singular-value spectra of the original weights~\citep{makhov2026compot}. In contrast, MORS directly scores candidate sparse factorizations under the same loss-aware metric used by the local compressor, aligning global allocation with both the deployed representation and its optimization objective, while not explicitly modeling cross-layer perturbation interactions.

\section{Method}
\label{sec:method}

\subsection{Loss-Aware Compression Objective}
\label{sec:loss_objective}

Consider a linear projection with weight matrix
$\mathbf{W}\in\mathbb{R}^{m\times n}$, input activations
$\mathbf{X}\in\mathbb{R}^{N\times m}$, and output $\mathbf{Y}=\mathbf{X}\mathbf{W}\in\R^{N\times n}.$
We replace $\mathbf{W}$ with a compressed approximation
$\widehat{\mathbf{W}}$ and denote the induced perturbation by $\mathbf{E}=\widehat{\mathbf{W}}-\mathbf{W}.$
Let $\mathcal{L}$ denote the calibration loss, viewed as a function of the projection weights $\mathbf{W}$ with all other model parameters fixed, and define $\Delta\mathcal L=\mathcal L(\widehat{\mathbf W})-\mathcal L(\mathbf W)$. A second-order Taylor expansion around the pretrained parameters gives
\begin{equation}
    \Delta\mathcal{L}
    \approx
    \left\langle \nabla_{\mathbf{W}}\mathcal{L},\mathbf{E}\right\rangle_F
    +
    \frac{1}{2}
    \operatorname{vec}(\mathbf{E})^\top
    \mathbf{H}_{\mathbf{W}}
    \operatorname{vec}(\mathbf{E}),
    \label{eq:taylor_loss}
\end{equation}
where $\mathbf{H}_{\mathbf{W}}$ is the curvature with respect to the projection weights. In this work we focus on the second-order contribution and omit the first-order term, treating the pretrained model as locally close to a stationary point. Retaining the first-order term preserves the quadratic
structure of the objective and only shifts its effective target weights
(see Appendix~\ref{app:empirical_fisher}).

Direct construction of $\mathbf{H}_{\mathbf{W}}$ is infeasible for
transformer projection matrices. We therefore replace the Hessian with the
empirical Fisher matrix, which provides a positive-semidefinite curvature
surrogate. Let
$\mathbf{G}=\partial\mathcal{L}/\partial\mathbf{Y}
\in\mathbb{R}^{N\times n}$
denote the output gradients collected on the calibration set. For an
individual token with input $\mathbf{x}$ and output gradient $\mathbf{g}$,
the gradient with respect to the projection weights is
$\mathbf{x}\mathbf{g}^{\top}$. The empirical Fisher block for
$\mathbf{W}$ is therefore
\begin{equation}
    \mathbf{F}_{\mathbf{W}}
    =
    \mathbb{E}
    \left[
        \operatorname{vec}(\mathbf{x}\mathbf{g}^{\top})
        \operatorname{vec}(\mathbf{x}\mathbf{g}^{\top})^{\top}
    \right].
    \label{eq:empirical_fisher}
\end{equation}

Although substantially more structured than the full Hessian,
$\mathbf{F}_{\mathbf{W}}$ is still prohibitively large to construct
explicitly. We therefore apply the Kronecker-Factored Approximate Curvature
(KFAC) approximation~\citep{martens2015kfac}, which factorizes the empirical
Fisher as
\begin{equation}
    \mathbf{F}_{\mathbf{W}}
    \approx
    \mathbf{B}\otimes\mathbf{A},
    \qquad
    \mathbf{A}
    =
    \mathbb{E}[\mathbf{x}\mathbf{x}^{\top}],
    \qquad
    \mathbf{B}
    =
    \mathbb{E}[\mathbf{g}\mathbf{g}^{\top}].
    \label{eq:kfac_fisher}
\end{equation}
Here, $\mathbf{A}$ captures correlations between the projection inputs,
while $\mathbf{B}$ captures correlations between its output gradients. Because
these empirical second-moment estimates are computed from a finite calibration
set and may therefore be rank-deficient or poorly conditioned,
we consider the damped matrices (see Appendix~\ref{app:kfac_derivation}) $\mathbf{A}_{\lambda}=\mathbf{A}+\lambda_x\mathbf{I}$, $\mathbf{B}_{\lambda}=\mathbf{B}+\lambda_g\mathbf{I}$,
and obtain the tractable second-order compression surrogate
\begin{equation}
    \mathcal{Q}(\mathbf{E})
    =
    \frac{1}{2}
    \operatorname{tr}
    \left(
        \mathbf{E}^\top
        \mathbf{A}_{\lambda}
        \mathbf{E}
        \mathbf{B}_{\lambda}
    \right).
    \label{eq:kfac_compression_loss}
\end{equation}

In this setting, each projection perturbation is evaluated independently around the pretrained model, corresponding to a block-diagonal approximation of the model-wide curvature that neglects cross-projection interactions. Setting $\mathbf{B}_{\lambda}=\mathbf{I}$ removes output-side curvature weighting, reducing the objective to an activation-aware approximation governed solely by the input-side metric $\mathbf{A}_{\lambda}$.

\begin{figure*}[t]
  \begin{center}
    \centerline{\includegraphics[width=0.8\textwidth]{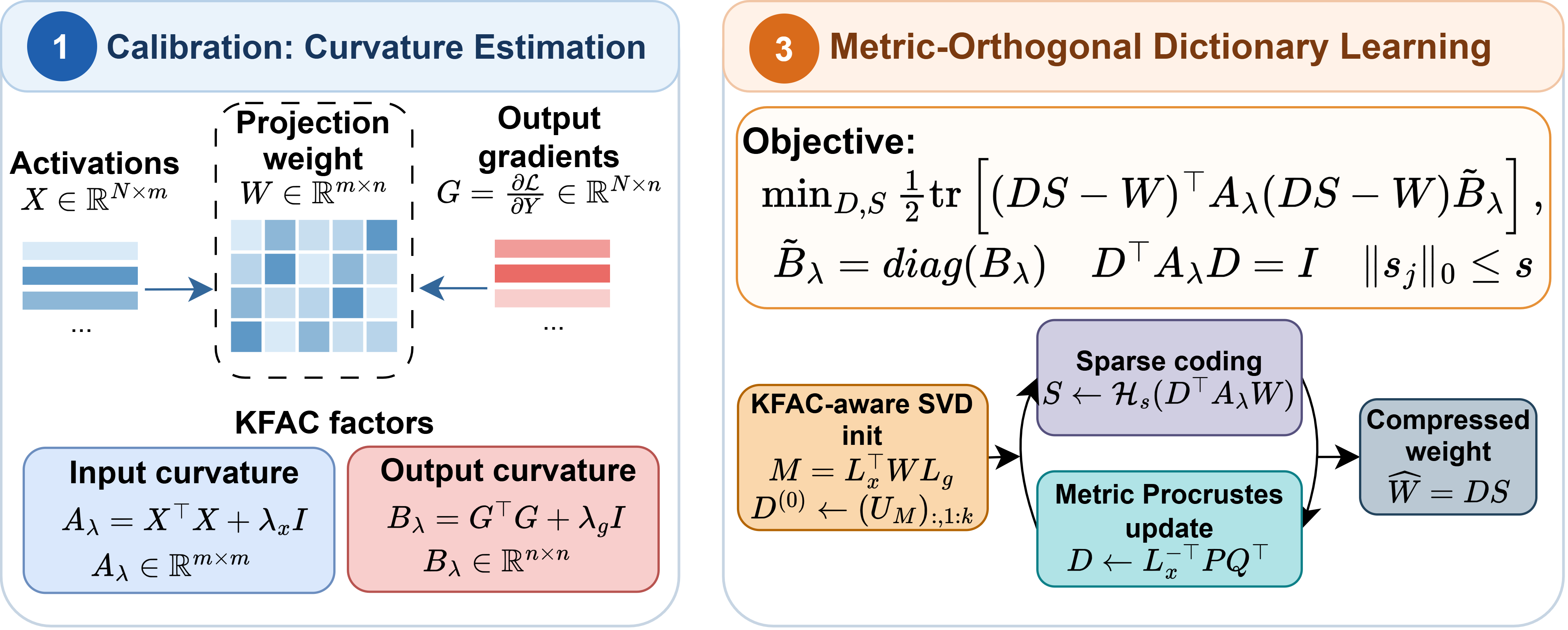}}
    \centerline{\includegraphics[width=\textwidth]{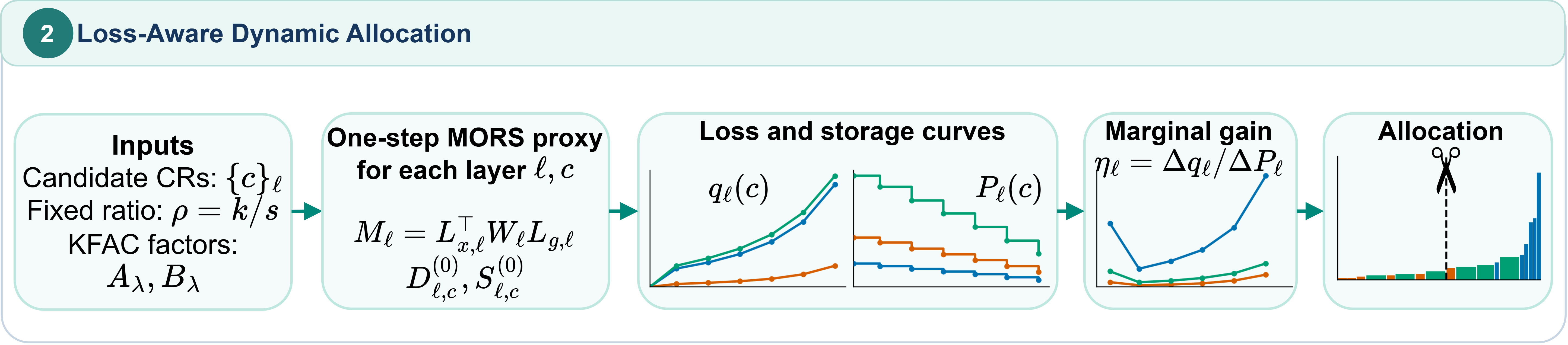}}
    \caption{Overview of MORS. Calibration provides the KFAC statistics used by both the metric-orthogonal sparse factorization and the loss-aware dynamic allocation.}
    \label{fig:mors_overview}
  \end{center}\vspace{-1cm}
\end{figure*}

\subsection{Metric-Orthogonal Sparse Dictionary Learning}
\label{sec:mors_factorization}

MORS represents a compressed projection as
$\widehat{\mathbf{W}}=\mathbf{D}\mathbf{S}$, where
$\mathbf{D}\in\mathbb{R}^{m\times k}$ is a dense dictionary and
$\mathbf{S}\in\mathbb{R}^{k\times n}$ is a sparse coefficient matrix.
We consider complete or undercomplete dictionaries ($k\leq m$), impose
orthogonality under the activation-side curvature metric,
$\mathbf{D}^{\top}\mathbf{A}_{\lambda}\mathbf{D}=\mathbf{I}_k$,
and constrain each coefficient column by
$\lVert\mathbf{s}_j\rVert_0\leq s$.
We follow COMPOT~\citep{makhov2026compot} for the dictionary-to-sparsity
parameterization and storage accounting. For an
$m\times n$ projection represented by a dense dictionary
$\mathbf{D}\in\mathbb{R}^{m\times k}$ and $s$ non-zero coefficients per
output column, the FP16-equivalent storage is
\begin{equation}
    P_{\mathrm{MORS}}
    =
    mk + sn + \frac{kn}{16},
    \label{eq:mors_storage}
\end{equation}
where the last term accounts for the binary support mask.
We define the compression ratio relative to the original dense matrix as
\begin{equation}
    \mathrm{CR}
    =
    1-\frac{P_{\mathrm{MORS}}}{mn}.
    \label{eq:mors_cr}
\end{equation}

Unlike COMPOT, which reformulates orthogonal sparse dictionary learning in a
whitened activation space and maps the learned dictionary back afterwards,
MORS defines the factorization directly in the original weight coordinates.
Substituting $\widehat{\mathbf{W}}=\mathbf{D}\mathbf{S}$ into the
loss-aware objective of~\eqref{eq:kfac_compression_loss} yields
\begin{equation}
    \min_{\mathbf{D},\mathbf{S}}
    \frac{1}{2}
    \operatorname{tr}
    \left[
        (\mathbf{D}\mathbf{S}-\mathbf{W})^{\top}
        \mathbf{A}_{\lambda}
        (\mathbf{D}\mathbf{S}-\mathbf{W})
        \mathbf{B}_{\lambda}
    \right]
    \quad
    \text{s.t.}
    \quad
    \mathbf{D}^{\top}\mathbf{A}_{\lambda}\mathbf{D}
    =
    \mathbf{I}_k,
    \qquad
    \lVert\mathbf{s}_j\rVert_0\leq s
    \ \forall j .
    \label{eq:mors_objective}
\end{equation}

To expose the geometry of this objective, we use the Cholesky decompositions
of the damped positive-definite curvature factors, $\mathbf{A}_{\lambda}
    =
    \mathbf{L}_x\mathbf{L}_x^{\top}$,
    $\mathbf{B}_{\lambda}
    =
    \mathbf{L}_g\mathbf{L}_g^{\top},$
where $\mathbf{L}_x$ and $\mathbf{L}_g$ are lower-triangular Cholesky
factors. Using the trace--Frobenius identity, the loss term in~\eqref{eq:mors_objective} can equivalently be written as
\begin{equation}
    \frac{1}{2}
    \left\|
        \mathbf{L}_x^\top
        (\mathbf{D}\mathbf{S}-\mathbf{W})
        \mathbf{L}_g
    \right\|_F^2 .
    \label{eq:mors_frobenius}
\end{equation}
Thus, the KFAC objective measures reconstruction error under a two-sided
curvature transformation, while the optimization variables
$\mathbf{D}$ and $\mathbf{S}$ remain in the original weight coordinates.

For the practical MORS solver, including dictionary initialization and both
alternating updates, we use the diagonal output-side surrogate
\begin{equation}
    \bar{\mathbf B}_{\lambda}
    =
    \operatorname{diag}(\mathbf B_{\lambda})
    =
    \operatorname{diag}(\beta_1,\ldots,\beta_n),
    \qquad
    \bar{\mathbf B}_{\lambda}
    =
    \bar{\mathbf L}_{g}\bar{\mathbf L}_{g}^{\top},
    \label{eq:diag_output_metric}
\end{equation}
where
$\bar{\mathbf L}_{g}
=\operatorname{diag}(\sqrt{\beta_1},\ldots,\sqrt{\beta_n})$.
The full output-side factor is retained for model-wide allocation in
Sec.~\ref{sec:dynamic_allocation}.

The resulting problem is jointly non-convex. To attack it, we first initialize the
dictionary and then solve it by alternating minimization, where each
iteration consists of two steps:
\emph{(a) Sparse coding}: fix $\mathbf{D}$ and solve for $\mathbf{S}$;
and \emph{(b) Dictionary update}: fix $\mathbf{S}$ and solve for
$\mathbf{D}$.

\paragraph{Dictionary initialization.}
We form the curvature-weighted weight matrix
\begin{equation}
    \mathbf{M}_{\mathrm{init}}
    =
    \mathbf{L}_x^\top\mathbf W\bar{\mathbf L}_g
    =
    \mathbf U\mathbf\Sigma\mathbf V^\top .
    \label{eq:mors_initialization}
\end{equation}
The dictionary is initialized from its leading $k$ left singular vectors,
mapped back to the original weight coordinates,
\begin{equation}
    \mathbf{D}^{(0)}
    =
    \mathbf{L}_x^{-\top}
    \mathbf{U}_{:,1:k}.
    \label{eq:mors_dictionary_initialization}
\end{equation}
This initialization satisfies
$\mathbf{D}^{(0)\top}\mathbf{A}_{\lambda}\mathbf{D}^{(0)}
=\mathbf{I}_k$
by construction and provides a loss-aware starting point for the subsequent
alternating optimization.

\paragraph{Loss-aware sparse coding.}
For a fixed metric-orthogonal dictionary $\mathbf{D}$, define
\begin{equation}
    \mathbf{Z}
    =
    \mathbf{D}^{\top}
    \mathbf{A}_{\lambda}
    \mathbf{W}.
    \label{eq:dense_coefficients}
\end{equation}
Using
$\mathbf{D}^{\top}\mathbf{A}_{\lambda}\mathbf{D}=\mathbf{I}_k$,
the coefficient-dependent part of~\eqref{eq:mors_objective} can be
completed to
\begin{equation}
    \min_{\mathbf{S}\in\mathcal{S}}
    \frac{1}{2}
    \operatorname{tr}
    \left[
        (\mathbf{S}-\mathbf{Z})^{\top}
        (\mathbf{S}-\mathbf{Z})
        \mathbf{B}_{\lambda}
    \right],
    \label{eq:sparse_coding_general}
\end{equation}
where $\mathcal{S}$ denotes the chosen sparsity constraint.
Without sparsity, the optimum is simply $\mathbf{S}=\mathbf{Z}$.
Sparse coding can therefore be interpreted as removing coefficients from
the dense optimum while minimizing the resulting increase in the local loss
surrogate.

For a general $\mathbf B_\lambda$, its off-diagonal entries couple
coefficient errors across output columns, preventing independent closed-form
support selection. This motivates the diagonal surrogate
$\bar{\mathbf B}_\lambda$ used by the practical solver above. Under this
surrogate, \eqref{eq:sparse_coding_general} reduces to
\begin{equation}
    \frac{1}{2}
    \sum_{j=1}^{n}
    \beta_j
    \left\|
        \mathbf{s}_j-\mathbf{z}_j
    \right\|_2^2 .
    \label{eq:diagonal_sparse_objective}
\end{equation}

Under the default per-column constraint
$\lVert\mathbf{s}_j\rVert_0\leq s$, the exact solution is ordinary
hard thresholding,
\begin{equation}
    \mathbf{s}_j
    \leftarrow
    \mathcal{H}_{s}(\mathbf{z}_j),
    \label{eq:mors_sparse_update}
\end{equation}
where $\mathcal{H}_s$ retains the $s$ largest-magnitude entries.
Although the objective is weighted by $\beta_j$, this factor is constant
within output column $j$ and therefore does not affect its support ordering.

The same formulation also permits a single sparsity budget over the complete
projection. In that case, setting coefficient $z_{ij}$ to zero incurs the
independent predicted loss increase
\begin{equation}
    \Delta_{ij}
    =
    \frac{1}{2}
    \beta_j z_{ij}^2,
    \label{eq:coefficient_loss_harm}
\end{equation}
so a budget of $K$ non-zero coefficients is optimally allocated by retaining
the $K$ largest values of $\Delta_{ij}$ over the complete coefficient
matrix. We compare per-column and projection-level sparsity experimentally
in Appendix~\ref{app:sparsity_ablation}.

\paragraph{Metric-orthogonal dictionary update.}
The dictionary subproblem admits a closed-form Procrustes solution for a
general output-side metric. In the practical alternating solver, however,
we use the same diagonal surrogate
$\overline{\mathbf{B}}_{\lambda}$ introduced for sparse coding so that both
block updates optimize a common surrogate objective.

For fixed $\mathbf{S}$, define
\begin{equation}
    \mathbf{R}
    =
    \mathbf{L}_x^{\top}
    \mathbf{W}
    \overline{\mathbf{B}}_{\lambda}
    \mathbf{S}^{\top}
    =
    \mathbf{P}\mathbf{\Sigma}\mathbf{Q}^{\top}.
    \label{eq:procrustes_matrix}
\end{equation}
Using the metric-orthogonality constraint, the dictionary-dependent
quadratic term is constant, reducing the update to a generalized orthogonal
Procrustes problem. Its global solution is
\begin{equation}
    \mathbf{D}
    \leftarrow
    \mathbf{L}_x^{-\top}
    \mathbf{P}\mathbf{Q}^{\top},
    \label{eq:metric_procrustes}
\end{equation}
which preserves
$\mathbf{D}^{\top}\mathbf{A}_{\lambda}\mathbf{D}
=\mathbf{I}_k$
by construction.

Starting from the initialized dictionary, MORS alternates between sparse-coding
and dictionary-update steps for a fixed number of iterations. Detailed
derivations of both subproblems and the convergence properties of the
alternating procedure are provided in
Appendix~\ref{app:osdl_derivations}.

\subsection{Loss-Aware Dynamic Compression Allocation}
\label{sec:dynamic_allocation}

A uniform compression ratio ignores substantial differences in redundancy and
loss sensitivity across transformer projections. MORS therefore constructs a
discrete loss--storage curve for each projection and distributes the global
parameter budget according to the predicted loss increase.

\paragraph{Loss-aware candidate scoring.}
For allocation, we evaluate candidate factorizations under the same
second-order KFAC loss surrogate introduced in~\eqref{eq:kfac_compression_loss}, retaining the full output-side
curvature. Using the Cholesky factors of the input- and output-side curvature matrices,
for each projection $i$ we form
\begin{equation}
\mathbf{M}_i
=
\mathbf{L}_{x,i}^{\top}
\mathbf{W}_i
\mathbf{L}_{g,i}
=
\mathbf{U}_i
\mathbf{\Sigma}_i
\mathbf{V}_i^{\top},
\label{eq:alloc_transformed_weight}
\end{equation}
requiring only one SVD per projection.

For a candidate compression ratio $c$, the storage constraint and fixed
$k/s$ ratio determine the dictionary width $k_i(c)$ and sparsity $s_i(c)$.
Following a one-step sparse approximation, we retain the leading
$k_i(c)$ singular directions and define
\begin{equation}
\mathbf{Z}_{i,c}
=
\left(
\mathbf{\Sigma}_i\mathbf{V}_i^\top
\right)_{1:k_i(c),:},
\qquad
\widetilde{\mathbf{Z}}_{i,c}
=
\mathcal{H}_{s_i(c)}
\left(
\mathbf{Z}_{i,c}
\right),
\label{eq:alloc_sparse_proxy}
\end{equation}
where $\mathcal{H}_{s}$ retains the $s$ largest-magnitude coefficients in
each output column. The corresponding predicted loss is
\begin{equation}
\widetilde q_i(c)
=
\frac{1}{2}
\left\|
\mathbf{M}_i
-
\mathbf{U}_{i,:,1:k_i(c)}
\widetilde{\mathbf{Z}}_{i,c}
\right\|_F^2 .
\label{eq:alloc_proxy}
\end{equation}
Since the retained singular vectors are orthonormal, this reduces to
\begin{equation}
\widetilde q_i(c)
=
\frac{1}{2}
\left(
\|\mathbf{M}_i\|_F^2
-
\|\widetilde{\mathbf{Z}}_{i,c}\|_F^2
\right).
\label{eq:alloc_fast_score}
\end{equation}
Thus, the complete candidate loss--storage curve can be evaluated from a
single SVD, without running the iterative MORS solver for every candidate.
The proxy is used only for model-wide allocation; after local compression
ratios are selected, each projection is compressed using the full MORS
factorization of Section~\ref{sec:mors_factorization}.

\paragraph{Global budget allocation.}
Together with its storage cost $P_i(c)$, each candidate defines a point
$(P_i(c),\widetilde q_i(c))$ on the projection-specific loss--storage curve.
Starting from the cheapest candidate for every projection, we iteratively
allocate additional parameters according to the marginal predicted loss
reduction
\begin{equation}
\eta_i(c\rightarrow c')
=
\frac{
\widetilde q_i(c)-\widetilde q_i(c')
}{
P_i(c')-P_i(c)
}.
\label{eq:alloc_marginal}
\end{equation}
At each step, the feasible upgrade with the largest $\eta_i$ is selected
until the global storage budget is exhausted. Complete candidate
construction and allocation details are provided in
Appendix~\ref{app:allocation_details}.
\section{Experiments}
\label{sec:experiments}

We evaluate MORS along four complementary dimensions: allocation quality,
comparison with state-of-the-art SVD-based methods, compatibility with
quantization and end-to-end inference efficiency, and sensitivity to
calibration and sparsity choices.

\subsection{Experimental Setup}
\label{sec:experimental_setup}

\textbf{Models.}
For comparisons with prior dictionary-based compression methods, we evaluate decoder-only language models across several architectures and scales:
Llama3.2-1B~\citep{meta2024llama32},
Llama3-8B~\citep{grattafiori2024llama3},
Qwen3-0.6B and Qwen3-8B~\citep{yang2025qwen3}. Comparisons with recent SVD-based methods additionally include Llama-7B~\citep{touvron2023llama} and Mistral-7B~\citep{jiang2023mistral}.
Following previous factorization-based compression methods, we compress
the linear projections in self-attention and MLP blocks while leaving
token embeddings and the language-model head unchanged.
To evaluate whether MORS extends beyond text-only LLMs, we additionally
consider the Parakeet-CTC-0.6B for automatic speech recognition~\citep{rekesh2023fast}
and Qwen3-VL-8B-Instruct for vision-language tasks~\citep{bai2025qwen3vl}.

\textbf{Compression configuration.}
Following COMPOT~\citep{makhov2026compot}, MORS uses $k/s=2$, complete or undercomplete
dictionaries, and 20 alternating updates. We use $\dagger$ to denote uniform allocation, where the same compression ratio
is applied independently to every projection; unmarked methods use their
corresponding dynamic allocation strategy. Compression ratio and storage are
defined in~\eqref{eq:mors_cr} and~\eqref{eq:mors_storage}.

\textbf{Calibration.}
For fair side-by-side comparisons, we match the calibration regime of the corresponding prior work. COMPOT-style experiments~\citep{makhov2026compot} use 256 FineWeb~\citep{penedo2024fineweb} sequences of length 1024; LEMS-style experiments~\citep{thoma2026lems} use 256 WikiText-2~\citep{merity2016pointer} sequences of length 2048; and comparisons with recent SVD-based methods, including LACE-SVD and Swift-SVD, use 256 WikiText-2 sequences of length 1024. In all settings, MORS uses a single offline forward--backward pass to accumulate activation and output-gradient statistics, without parameter updates or post-compression finetuning.

\textbf{Evaluation.}
We follow the evaluation protocol associated with each comparison. COMPOT-style experiments~\citep{makhov2026compot} report zero-shot accuracy on PIQA~\citep{bisk2020piqa}, HellaSwag~\citep{zellers2019hellaswag}, LAMBADA~\citep{paperno2016lambada}, ARC-Easy/Challenge~\citep{clark2018arc}, SciQ~\citep{welbl2017sciq}, RACE~\citep{lai2017race}, and MMLU~\citep{hendrycks2021mmlu}, together with WikiText-2 and LAMBADA perplexity. For comparisons with LEMS~\citep{thoma2026lems} and recent SVD-based methods, we follow their evaluation setting using downstream zero-shot accuracy together with perplexity on WikiText-2, C4~\citep{raffel2020t5}, and Penn Treebank~\citep{marcus1993ptb}. Results obtained under different protocols are compared only within their corresponding tables.

\textbf{Baselines.}
Under the COMPOT-style protocol, we compare against SVD-LLM~\citep{wang2025svdllm}, 
COMPOT~\citep{makhov2026compot}, and a controlled KFAC-SVD baseline. KFAC-SVD is the rank-constrained counterpart of the MORS objective and uses
the same KFAC statistics and damping while retaining the full output-side
metric $\mathbf{B}_\lambda$. Implementation details and additional variants
are provided in Appendix~\ref{app:kfac_svd_details}.

For the SVD-based comparisons, we include the baselines reported by LEMS~\citep{thoma2026lems}, including Uniform, SVD-LLM V2~\citep{wang2025svdllmv2}, ARS~\citep{gao2024adaptive}, together with recent SVD-based methods such as Swift-SVD~\citep{qi2026swiftsvd}, ZS-SVD~\citep{abbasi2026zerosum}, and LACE-SVD~\citep{liu2026lacesvd}. When following their published calibration and evaluation protocols, we use
the corresponding published baseline results directly.

\subsection{Main Results}
\label{sec:main_results}

\textbf{Method decomposition.}
Table~\ref{tab:main_compot} separates the effects of the local factorization
and dynamic allocation by comparing COMPOT and MORS under uniform allocation
($\dagger$) and with their respective allocation strategies.
Under uniform allocation, MORS generally improves reconstruction quality,
particularly perplexity, while dynamic allocation provides substantial
additional gains. Across all four models and compression ratios, full MORS
consistently improves average accuracy over full COMPOT and generally yields
lower perplexity.
Detailed metrics are provided in Appendix~\ref{app:full_results}, with
additional evaluation on BBH~\citep{suzgun2023bbh}, GPQA~\citep{rein2024gpqa}, IFEval~\citep{zhou2023ifeval}, MATH-Hard~\citep{hendrycks2021math}, MMLU-Pro~\citep{wang2024mmlupro}, and MuSR~\citep{sprague2024musr} in
Appendix~\ref{app:recent_benchmarks}.

\begin{table*}[t] 
\centering
\caption{
MORS component decomposition across model scales.
We report average accuracy ($\uparrow$), WikiText perplexity ($\downarrow$),
and LAMBADA perplexity ($\downarrow$).
$\dagger$ denotes uniform allocation; otherwise, COMPOT uses its original
dynamic allocator and MORS uses the proposed loss-aware allocator.
COMPOT results are reproduced under the same evaluation setup.
Best compressed results within each model and compression ratio are shown in
\textbf{bold}.
}
\label{tab:main_compot}

\setlength{\tabcolsep}{3.3pt}
\renewcommand{\arraystretch}{1.05}

\resizebox{\textwidth}{!}{%
\begin{tabular}{l ccc ccc ccc ccc ccc ccc}
\toprule


\multirow{3}{*}{Method}
& \multicolumn{9}{c}{\textbf{Llama3-8B}
  \; (dense: 70.36 / 7.26 / 3.09)}
& \multicolumn{9}{c}{\textbf{Qwen3-8B}
  \; (dense: 70.45 / 12.22 / 4.58)}
\\
\cmidrule(lr){2-10}
\cmidrule(lr){11-19}

& \multicolumn{3}{c}{CR = 0.2}
& \multicolumn{3}{c}{CR = 0.3}
& \multicolumn{3}{c}{CR = 0.4}
& \multicolumn{3}{c}{CR = 0.2}
& \multicolumn{3}{c}{CR = 0.3}
& \multicolumn{3}{c}{CR = 0.4}
\\
\cmidrule(lr){2-4}
\cmidrule(lr){5-7}
\cmidrule(lr){8-10}
\cmidrule(lr){11-13}
\cmidrule(lr){14-16}
\cmidrule(lr){17-19}

& Avg. & Wiki. & LAMB.
& Avg. & Wiki. & LAMB.
& Avg. & Wiki. & LAMB.
& Avg. & Wiki. & LAMB.
& Avg. & Wiki. & LAMB.
& Avg. & Wiki. & LAMB.
\\
\midrule

COMPOT$^\dagger$
& 64.52 & 12.70 & 5.20
& 57.95 & 20.90 & 8.48
& 46.74 & 62.06 & 41.67
& 66.40 & 15.92 & 5.66
& 63.04 & 18.44 & 6.25
& 54.73 & 25.32 & 9.82
\\

MORS$^\dagger$
& 64.63 & 11.16 & 4.07
& 57.34 & 16.93 & 6.35
& 46.60 & 38.96 & 24.11
& 69.12 & \textbf{13.67} & 4.46
& 62.44 & 18.44 & 5.64
& 53.28 & 24.74 & 10.40
\\

COMPOT
& 65.28 & 12.15 & 4.61
& 60.91 & 17.42 & 6.56
& 51.67 & 42.97 & 21.68
& 67.17 & 15.30 & 5.52
& 65.40 & 17.59 & 5.30
& 59.00 & 22.79 & \textbf{6.42}
\\

\textbf{MORS}
& \textbf{67.92} & \textbf{9.51} & \textbf{3.25}
& \textbf{64.46} & \textbf{12.22} & \textbf{3.79}
& \textbf{56.90} & \textbf{19.79} & \textbf{7.13}
& \textbf{69.75} & 14.42 & \textbf{4.17}
& \textbf{67.79} & \textbf{17.08} & \textbf{4.52}
& \textbf{62.02} & \textbf{21.54} & 8.78
\\


\midrule
\addlinespace[1pt]

\multirow{3}{*}{Method}
& \multicolumn{9}{c}{\textbf{Llama3.2-1B}
  \; (dense: 57.61 / 11.57 / 5.73)}
& \multicolumn{9}{c}{\textbf{Qwen3-0.6B}
  \; (dense: 50.27 / 26.14 / 24.76)}
\\
\cmidrule(lr){2-10}
\cmidrule(lr){11-19}

& \multicolumn{3}{c}{CR = 0.2}
& \multicolumn{3}{c}{CR = 0.3}
& \multicolumn{3}{c}{CR = 0.4}
& \multicolumn{3}{c}{CR = 0.2}
& \multicolumn{3}{c}{CR = 0.3}
& \multicolumn{3}{c}{CR = 0.4}
\\
\cmidrule(lr){2-4}
\cmidrule(lr){5-7}
\cmidrule(lr){8-10}
\cmidrule(lr){11-13}
\cmidrule(lr){14-16}
\cmidrule(lr){17-19}

& Avg. & Wiki. & LAMB.
& Avg. & Wiki. & LAMB.
& Avg. & Wiki. & LAMB.
& Avg. & Wiki. & LAMB.
& Avg. & Wiki. & LAMB.
& Avg. & Wiki. & LAMB.
\\
\midrule

COMPOT$^\dagger$
& 48.51 & 24.67 & 20.62
& 40.83 & 55.30 & 84.25
& 31.59 & 284.45 & 2154.54
& 39.97 & 1391.85 & 423.69
& 35.70 & 3098.15 & 3551.39
& 30.14 & 6718.34 & 119228.28
\\

MORS$^\dagger$
& 48.24 & 20.69 & 16.39
& 42.32 & 36.77 & 42.68
& 35.22 & 99.79 & 325.93
& 44.09 & 61.07 & 101.67
& 37.28 & 1608.50 & 397.65
& 32.65 & 12735.48 & 5653.97
\\

COMPOT
& 50.06 & 20.71 & 13.97
& 45.01 & 35.68 & 32.35
& 37.62 & 129.28 & 195.41
& 40.92 & 70.35 & 192.69
& 39.13 & 245.34 & 382.29
& 34.65 & 3824.49 & 4986.30
\\

\textbf{MORS}
& \textbf{52.52} & \textbf{15.85} & \textbf{9.42}
& \textbf{48.16} & \textbf{22.67} & \textbf{15.01}
& \textbf{42.35} & \textbf{44.01} & \textbf{44.83}
& \textbf{46.40} & \textbf{41.22} & \textbf{24.44}
& \textbf{44.87} & \textbf{57.56} & \textbf{39.41}
& \textbf{41.51} & \textbf{94.59} & \textbf{69.38}
\\

\bottomrule
\end{tabular}%
}
\end{table*}
\paragraph{Comparison with SVD-based methods.}
Table~\ref{tab:main_lems} compares MORS with SVD-based compression and
allocation baselines under the evaluation protocol of
LEMS~\citep{thoma2026lems}.
\begin{table*}[t] 
\centering
\caption{
MORS comparison with SVD-based dynamic methods reported by
LEMS~\citep{thoma2026lems}. Best metrics are highlighted with \textbf{bold}.
}
\label{tab:main_lems}
\resizebox{\textwidth}{!}{%
\renewcommand{\arraystretch}{1.05}
\begin{tabular}{cl|cccc|cccc|cccc}
\hline
\multirow{2}{*}{CR} &
\multirow{2}{*}{Allocation} &
\multicolumn{4}{c|}{Mistral-7B} &
\multicolumn{4}{c|}{Llama3-8B} &
\multicolumn{4}{c}{Qwen3-8B} \\
\cline{3-6}
\cline{7-10}
\cline{11-14}
& &
Wiki$\downarrow$ & C4$\downarrow$ & PTB$\downarrow$ & Avg. Acc.$\uparrow$ &
Wiki$\downarrow$ & C4$\downarrow$ & PTB$\downarrow$ & Avg. Acc.$\uparrow$ &
Wiki$\downarrow$ & C4$\downarrow$ & PTB$\downarrow$ & Avg. Acc.$\uparrow$ \\
\hline

\multicolumn{2}{c|}{Original model}
& 5.25 & 8.10 & 27.72 & 63.95
& 6.14 & 9.47 & 9.90 & 63.34
& 9.71 & 15.52 & 15.43 & 62.03 \\

\hline

\multirow{6}{*}{0.20}
& Uniform
& 7.14 & 19.43 & 64.84 & 52.35
& 11.44 & 52.00 & 80.06 & 47.69
& 12.52 & 31.85 & 47.25 & 53.56 \\

& SVD-LLM V2
& 7.13 & 19.35 & 64.84 & 52.68
& 11.40 & 52.00 & 80.38 & 47.70
& 12.52 & 31.72 & 47.44 & 53.36 \\

& ARS
& 7.26 & 11.74 & 47.71 & 54.58
& 11.81 & 20.44 & 28.83 & 54.31
& 11.58 & 22.41 & 25.05 & 55.66 \\

& LEMS
& 5.98 & 11.24 & 37.09 & 57.67
& 8.16 & 17.52 & 22.80 & 55.99
& \textbf{10.38} & \textbf{18.32} & \textbf{18.32} & 59.28 \\

\cdashline{2-14}

& MORS$^\dagger$
& 5.94 & 10.75 & 40.57 & 57.84
& 8.12 & 18.87 & 20.72 & 56.78
& 11.09 & 21.72 & 23.85 & 56.98 \\

& MORS
& \textbf{5.67} & \textbf{9.49} & \textbf{32.60} & \textbf{60.15}
& \textbf{7.22} & \textbf{14.93} & \textbf{14.02} & \textbf{59.81}
& 10.75 & 19.47 & 19.17 & \textbf{59.84} \\

\hline

\multirow{6}{*}{0.40}
& Uniform
& 14.38 & 72.05 & 208.48 & 39.10
& 48.56 & 475.36 & 1312.50 & 34.39
& 21.68 & 101.61 & 195.85 & 39.63 \\

& SVD-LLM V2
& 14.90 & 73.18 & 209.30 & 39.29
& 47.53 & 467.99 & 1242.65 & 34.43
& 21.42 & 96.95 & 189.82 & 39.74 \\

& ARS
& 19.43 & 37.09 & 166.87 & 40.83
& 28.77 & 56.55 & 112.03 & 40.57
& 29.51 & 83.91 & 161.10 & 40.72 \\

& LEMS
& 10.58 & 34.37 & 124.00 & 45.60
& 17.86 & 81.01 & 201.28 & 43.09
& 15.70 & 57.22 & 120.66 & 45.51 \\

\cdashline{2-14}

& MORS$^\dagger$
& 9.20 & 31.11 & 102.00 & 45.00
& 16.39 & 95.82 & 139.42 & 40.88
& 15.16 & 54.60 & 87.25 & 44.55 \\

& MORS
& \textbf{8.24} & \textbf{23.12} & \textbf{79.44} & \textbf{48.42}
& \textbf{11.09} & \textbf{43.19} & \textbf{65.86} & \textbf{48.78}
& \textbf{14.47} & \textbf{38.72} & \textbf{65.86} & \textbf{52.30} \\

\hline
\end{tabular}
}\vspace{-0.2cm}
\end{table*}

MORS achieves the highest average accuracy across all three models at both
compression ratios. The advantage becomes more pronounced at
$\mathrm{CR}=0.4$, where MORS improves over LEMS by $2.82$, $5.69$, and
$6.79$ percentage points on Mistral-7B, Llama3-8B, and Qwen3-8B,
respectively, while also reducing all reported perplexities.
At $\mathrm{CR}=0.2$, MORS also improves average accuracy across all three
models; on Qwen3-8B, LEMS retains slightly lower perplexity,
showing that
improvements in perplexity do not necessarily translate into higher
downstream accuracy.

Additional comparisons with recent SVD-based methods, including
Swift-SVD~\citep{qi2026swiftsvd}, ZS-SVD~\citep{abbasi2026zerosum},
and LACE-SVD~\citep{liu2026lacesvd}, are provided in
Appendix~\ref{app:recent_svd}.

\textbf{Compatibility with Post-Training Quantization.}
\label{sec:quantization}
Sparse factorization and quantization remove complementary forms of redundancy. We apply GPTQ~\citep{frantar2023gptq} after factorization and compare methods at the same reported weight-memory budget on Llama-7B~\citep{touvron2023llama}. This experiment tests whether the gain from loss-aware sparse factorization is preserved after quantizing the stored factors.




\begin{table*}[t]
\centering

\begin{minipage}[t]{0.51\textwidth}
\vspace{0pt}
\centering

\begin{minipage}[t][4.8\baselineskip][t]{\linewidth}
\caption{
Post-training quantization on LLaMA-7B at a matched 2.8\,GB weight-memory
budget. QCR and FCR denote quantization and factorization compression ratios.
}
\label{tab:gptq}
\end{minipage}

\renewcommand{\arraystretch}{1.05}
\setlength{\tabcolsep}{3.5pt}
\resizebox{\linewidth}{!}{%
\begin{tabular}{lccc}
\toprule
Method & QCR & FCR & Wiki. PPL$\downarrow$ \\
\midrule
GPTQ-3bit
& 0.81 & -- & 16.28 \\
SVD-LLM V2 + GPTQ-4bit
& 0.75 & 0.25 & 9.97 \\
COMPOT$^\dagger$ + GPTQ-4bit
& 0.75 & 0.25 & 9.93 \\
COMPOT + GPTQ-4bit
& 0.75 & 0.25 & 9.62 \\
\midrule
MORS$^\dagger$ + GPTQ-4bit
& 0.75 & 0.25 & 9.34 \\
\textbf{MORS + GPTQ-4bit}
& 0.75 & 0.25 & \textbf{8.72} \\
\bottomrule
\end{tabular}%
}
\end{minipage}%
\hfill%
\begin{minipage}[t]{0.46\textwidth}
\vspace{0pt}
\centering

\begin{minipage}[t][4.8\baselineskip][t]{\linewidth}
\caption{
A100 decode latency averaged over prompt lengths 128, 512, and 2048.
Speedup is relative to SVD-LLM.
}
\label{tab:runtime_macko_vs_svd}
\end{minipage}

\renewcommand{\arraystretch}{1.05}
\setlength{\tabcolsep}{3.5pt}
\resizebox{\linewidth}{!}{%
\begin{tabular}{ccccc}
\toprule
\multirow{2}{*}{Model}
& \multirow{2}{*}{CR}
& \multicolumn{2}{c}{Latency (ms/token) $\downarrow$}
& \multirow{2}{*}{Speedup}
\\
\cmidrule(lr){3-4}
& & SVD-LLM & MORS & \\
\midrule

\multirow{2}{*}{Llama3-8B}
& 0.3 & 27.14 & 22.66 & 1.20$\times$ \\
& 0.4 & 27.06 & 23.23 & 1.17$\times$ \\
\cmidrule(lr){2-5}
\multirow{2}{*}{Qwen3-8B}
& 0.3 & 37.99 & 33.28 & 1.14$\times$ \\
& 0.4 & 37.61 & 33.49 & 1.12$\times$ \\
\bottomrule
\end{tabular}%
}
\end{minipage}\vspace{-0.3cm}

\end{table*}

At the matched 2.8\,GB weight-memory budget, MORS+GPTQ achieves a WikiText
perplexity of 8.72, compared with 9.62 for COMPOT+GPTQ and 9.97 for
SVD-LLM V2+GPTQ. Uniform MORS also improves over uniform COMPOT
(9.34 vs.\ 9.93), while dynamic allocation further reduces MORS perplexity
from 9.34 to 8.72. Thus, the advantage of MORS is preserved after 4-bit
quantization of the stored factors.

\textbf{Inference efficiency.}
\label{sec:inference_efficiency}
Previous runtime evidence for sparse dictionary compression focused on a
selective deployment regime. In particular, CoSpaDi~\citep{makhov2026cospadi}
compressed only the wide MLP up and gate projections, where the
dense-times-sparse operator is especially favorable. Here, we evaluate a
more demanding whole-model setting in which MORS compression is applied
throughout the transformer rather than only to the up/gate branches.

For practical autoregressive inference on NVIDIA A100 GPUs, we combine MORS
with a hardware-aware runtime consisting of A100-specialized MACKO~\citep{macko2026macko} kernels and system-level MLP optimizations. We compare this runtime
with the standard SVD-LLM factorized implementation, where the two low-rank
factors are evaluated using dense matrix multiplications.
Table~\ref{tab:runtime_macko_vs_svd} reports decode latency averaged across prompt lengths of
128, 512, and 2048 tokens. Despite compressing the full model, MORS is
consistently faster than SVD-LLM across all tested settings.


\textbf{Extension to Other Modalities.}
\label{sec:other_modalities}
We additionally test whether the same factorization extends beyond text-only LLMs. For vision--language evaluation, we compress the language module of Qwen3-VL-8B-Instruct~\citep{bai2025qwen3vl} and evaluate on MMMU~\citep{yue2024mmmu}, OCRBench~\citep{liu2024ocrbench}, RealWorldQA~\citep{xai2024realworldqa}, and MMStar~\citep{chen2024mmstar}. At $\mathrm{CR}=0.3$,
dynamic MORS achieves the highest four-benchmark average of $0.6262$,
compared with $0.6038$ for dynamic COMPOT. For speech recognition, we compress NVIDIA Parakeet-CTC-0.6B based on FastConformer~\citep{rekesh2023fast}. It outperforms existing methods for all compression rates and at higher $\mathrm{CR}=0.4$, MORS reduces WER from $2.50/5.10$ for COMPOT to $2.24/4.50$ on LibriSpeech test-clean/test-other~\citep{panayotov2015librispeech}. Full modality-specific settings and results are reported in Appendix~\ref{app:additional_modalities}.

\subsection{Ablation Studies}
\label{sec:ablations}

Unless stated otherwise, ablations use the COMPOT-style protocol and Qwen3-0.6B. We study calibration sensitivity and model-wide allocation.

\textbf{Calibration data.}
Table~\ref{tab:main_data_ablation} studies the sensitivity of the allocator to the calibration set on Qwen3-0.6B at $\mathrm{CR}=0.2$. Increasing the number of FineWeb samples from 64 to 256 consistently improves both downstream accuracy and perplexity. At a fixed budget of 256 sequences, performance remains moderately dependent on the calibration distribution: Alpaca gives the highest average accuracy, while WikiText yields the lowest WikiText perplexity. Overall, the allocator benefits from larger calibration sets without requiring a narrowly matched calibration distribution.

\begin{table*}[t]
\centering

\begin{minipage}[t]{0.50\textwidth}
\vspace{0pt}
\centering

\begin{minipage}[t][2.6\baselineskip][t]{\linewidth}
\caption{
Allocation strategies for MORS on Qwen3-0.6B at 20\% compression.
}
\label{tab:main_alloc_ablation}
\end{minipage}

\renewcommand{\arraystretch}{1.05}
\setlength{\tabcolsep}{4pt}

\resizebox{0.9\linewidth}{!}{%
\begin{tabular}{lccc}
\toprule
Allocation
& Avg. Acc.$\uparrow$
& Wiki. PPL$\downarrow$
& LAMB. PPL$\downarrow$ \\
\midrule
Uniform & 37.9 & 565.8 & 338.9 \\
LEMS    & 41.9 & \textbf{37.2} & 77.2 \\
LASER   & 42.8 & 41.9 & 60.0 \\
COMPOT  & 40.9 & 46.5 & 99.6 \\
MORS    & \textbf{44.9} & 39.6 & \textbf{39.5} \\
\bottomrule
\end{tabular}%
}
\end{minipage}%
\hfill%
\begin{minipage}[t]{0.45\textwidth}
\vspace{0pt}
\centering

\begin{minipage}[t][2.6\baselineskip][t]{\linewidth}
\caption{
Calibration data influence on MORS with Qwen3-0.6B at 20\% compression.
}
\label{tab:main_data_ablation}
\end{minipage}

\renewcommand{\arraystretch}{1.05}
\setlength{\tabcolsep}{4pt}

\resizebox{\linewidth}{!}{%
\begin{tabular}{lcccc}
\toprule
Data & $N$
& Avg. Acc.$\uparrow$
& Wiki. PPL$\downarrow$
& LAMB. PPL$\downarrow$ \\
\midrule
FineWeb  & 64  & 43.87 & 54.45 & 53.63 \\
FineWeb  & 128 & 45.31 & 46.23 & 36.27 \\
FineWeb  & 256 & 46.40 & 41.22 & \textbf{24.44} \\
\midrule
WikiText & 256 & 44.11 & \textbf{37.14} & 32.76 \\
Alpaca   & 256 & \textbf{47.31} & 48.74 & 34.88 \\
\bottomrule
\end{tabular}%
}
\end{minipage}
\vspace{-0.3cm}
\label{tab:allocation_calibration_ablation}
\end{table*}

\textbf{Dynamic allocation.}
\label{sec:allocation_ablation}
To isolate the effect of model-wide budget allocation, we fix the local MORS
factorization and vary only the allocation strategy, comparing uniform
allocation with LEMS, LASER, COMPOT, and the proposed MORS allocator.
All methods use the same global storage budget and LEMS-style calibration
protocol.

As shown in Table~\ref{tab:main_alloc_ablation}, MORS achieves the highest
average downstream accuracy and lowest LAMBADA. LEMS yields the lowest WikiText-2 perplexity, indicating that
perplexity and downstream accuracy need not favor the same allocation.
Detailed task-level results are provided in
Appendix~\ref{app:dynamic_alloc_full}.

\vspace{-0.2cm}\section{Conclusions and Limitations}\vspace{-0.2cm}
\label{sec:conclusion}

We introduced \textbf{MORS}, a loss-aware sparse dictionary framework for
post-training compression. MORS combines metric-orthogonal sparse
factorization with a Kronecker-factored empirical Fisher approximation and
uses the same loss-aware geometry for model-wide allocation. Across multiple
model families and compression ratios, MORS consistently improves over
reconstruction-based sparse compression and strong SVD-based baselines, while
remaining compatible with quantization and efficient sparse inference.

MORS relies on several approximations. Each projection is evaluated
independently around the pretrained model, ignoring cross-projection
interactions and activation drift after compression. The curvature is
approximated using empirical Fisher/KFAC statistics, and the practical sparse
solver further diagonalizes the output-side metric. Finally, the quadratic
loss model is local and can become less accurate under severe compression.
Addressing these interactions and updating loss statistics during compression
are promising directions for future work.

\subsection*{AI use statement}

Generative AI tools were used to assist with text polishing, grammar and
spelling checks, and improving the clarity of the manuscript. They were also
used for retrieval and discovery of potentially relevant related work.
All AI-assisted edits were reviewed by the authors, and references identified
with AI assistance were independently verified against their original sources.
The authors take full responsibility for the final content of the paper.

\subsection*{Ethics statement}

This work studies post-training compression of existing neural networks and
does not involve human subjects or collection of personal or sensitive data.
Experiments use publicly available pretrained models and benchmark datasets.
As with other model-compression techniques, MORS may make deployment of large
models less resource-intensive; compressed models can therefore inherit and
potentially facilitate the same beneficial or harmful uses, biases, and failure
modes as the original models. We do not introduce new training data or modify
the intended safety behavior of the evaluated models.

\subsection*{Reproducibility statement}

We provide the complete MORS formulation and optimization procedure in
Sec.~\ref{sec:method}, with derivations and dynamic-allocation details in the
appendices. Experimental protocols and baselines are described in
Sec.~\ref{sec:experiments}, default implementation hyperparameters are reported
in Appendix~\ref{app:implementation}, and complete task-level results and
ablations are provided in the corresponding experimental appendices.
All reported compression ratios use the storage accounting defined in the main
text, and no post-compression finetuning is used.



\bibliography{iclr2027_conference}

\begin{thebibliography}{52}
\providecommand{\natexlab}[1]{#1}
\providecommand{\url}[1]{\texttt{#1}}
\expandafter\ifx\csname urlstyle\endcsname\relax
  \providecommand{\doi}[1]{doi: #1}\else
  \providecommand{\doi}{doi: \begingroup \urlstyle{rm}\Url}\fi

\bibitem[Abbasi et~al.(2026)Abbasi, Thrash, Qin, Sharma, Seifi, and
  Kolouri]{abbasi2026zerosum}
Ali Abbasi, Chayne Thrash, Haoran Qin, Shansita Sharma, Sepehr Seifi, and
  Soheil Kolouri.
\newblock Zero sum {SVD}: Balancing loss sensitivity for low rank {LLM}
  compression.
\newblock In \emph{Forty-third International Conference on Machine Learning},
  2026.
\newblock URL \url{https://openreview.net/forum?id=tAdsDOkRBw}.

\bibitem[Aharon et~al.(2006)Aharon, Elad, and Bruckstein]{aharon2006ksvd}
Michal Aharon, Michael Elad, and Alfred~M. Bruckstein.
\newblock {K-SVD}: An algorithm for designing overcomplete dictionaries for
  sparse representation.
\newblock \emph{IEEE Transactions on Signal Processing}, 54\penalty0
  (11):\penalty0 4311--4322, 2006.
\newblock \doi{10.1109/TSP.2006.881199}.

\bibitem[Bai et~al.(2025)Bai, Cai, Chen, Chen, Chen, Cheng, Deng, Ding, Gao,
  Ge, Ge, Guo, Huang, Huang, Huang, Hui, Jiang, Li, Li, Li, Li, Lin, Lin, Liu,
  Liu, Liu, Liu, Liu, Liu, Lu, Luo, Lv, Men, Meng, Ren, Ren, Song, Sun, Tang,
  Tu, Wan, Wang, Wang, Wang, Wang, Xie, Xu, Xu, Xu, Yang, Yang, Yang, Yang, Yu,
  Zhang, Zhang, Zhang, Zheng, Zhong, Zhou, Zhou, Zhou, Zhu, and
  Zhu]{bai2025qwen3vl}
Shuai Bai, Yuxuan Cai, Ruizhe Chen, Keqin Chen, Xionghui Chen, Zesen Cheng,
  Lianghao Deng, Wei Ding, Chang Gao, Chunjiang Ge, Wenbin Ge, Zhifang Guo,
  Qidong Huang, Jie Huang, Fei Huang, Binyuan Hui, Shutong Jiang, Zhaohai Li,
  Mingsheng Li, Mei Li, Kaixin Li, Zicheng Lin, Junyang Lin, Xuejing Liu,
  Jiawei Liu, Chenglong Liu, Yang Liu, Dayiheng Liu, Shixuan Liu, Dunjie Lu,
  Ruilin Luo, Chenxu Lv, Rui Men, Lingchen Meng, Xuancheng Ren, Xingzhang Ren,
  Sibo Song, Yuchong Sun, Jun Tang, Jianhong Tu, Jianqiang Wan, Peng Wang,
  Pengfei Wang, Qiuyue Wang, Yuxuan Wang, Tianbao Xie, Yiheng Xu, Haiyang Xu,
  Jin Xu, Zhibo Yang, Mingkun Yang, Jianxin Yang, An~Yang, Bowen Yu, Fei Zhang,
  Hang Zhang, Xi~Zhang, Bo~Zheng, Humen Zhong, Jingren Zhou, Fan Zhou, Jing
  Zhou, Yuanzhi Zhu, and Ke~Zhu.
\newblock Qwen3-vl technical report.
\newblock \emph{arXiv preprint arXiv:2511.21631}, 2025.

\bibitem[Bao et~al.(2013)Bao, Cai, and Ji]{bao2013orthogonal}
Chenglong Bao, Jian-Feng Cai, and Hui Ji.
\newblock Fast sparsity-based orthogonal dictionary learning for image
  restoration.
\newblock In \emph{Proceedings of the IEEE International Conference on Computer
  Vision}, pp.\  3384--3391, 2013.

\bibitem[Bisk et~al.(2020)Bisk, Zellers, Le~Bras, Gao, and Choi]{bisk2020piqa}
Yonatan Bisk, Rowan Zellers, Ronan Le~Bras, Jianfeng Gao, and Yejin Choi.
\newblock {PIQA}: Reasoning about physical commonsense in natural language.
\newblock In \emph{Proceedings of the AAAI Conference on Artificial
  Intelligence}, volume~34, pp.\  7432--7439, 2020.
\newblock \doi{10.1609/aaai.v34i05.6239}.

\bibitem[Chekalina et~al.(2026)Chekalina, Moskovskiy, Matveeva, Kuznetsov, and
  Frolov]{chekalina2026mff}
Viktoriia~A. Chekalina, Daniil Moskovskiy, Tatyana Matveeva, Andrey Kuznetsov,
  and Evgeny Frolov.
\newblock Scalable kronecker-factored fisher approximation for neural network
  parameter sensitivity.
\newblock In \emph{Forty-third International Conference on Machine Learning},
  2026.

\bibitem[Chen et~al.(2024)Chen, Li, Dong, Zhang, Zang, Chen, Duan, Wang, Qiao,
  Lin, and Zhao]{chen2024mmstar}
Lin Chen, Jinsong Li, Xiaoyi Dong, Pan Zhang, Yuhang Zang, Zehui Chen, Haodong
  Duan, Jiaqi Wang, Yu~Qiao, Dahua Lin, and Feng Zhao.
\newblock Are we on the right way for evaluating large vision-language models?
\newblock In \emph{The Thirty-eighth Annual Conference on Neural Information
  Processing Systems}, 2024.
\newblock URL \url{https://openreview.net/forum?id=evP9mxNNxJ}.

\bibitem[Chen et~al.(2021)Chen, Yu, Dhillon, and Hsieh]{chen2021drone}
Patrick~H. Chen, Hsiang-Fu Yu, Inderjit~S. Dhillon, and Cho-Jui Hsieh.
\newblock {DRONE}: Data-aware low-rank compression for large nlp models.
\newblock In \emph{Advances in Neural Information Processing Systems},
  volume~34, pp.\  29321--29334. Curran Associates, Inc., 2021.
\newblock URL
  \url{https://proceedings.neurips.cc/paper/2021/hash/f56de5ef149cf0aedcc8f4797031e229-Abstract.html}.

\bibitem[Clark et~al.(2018)Clark, Cowhey, Etzioni, Khot, Sabharwal, Schoenick,
  and Tafjord]{clark2018arc}
Peter Clark, Isaac Cowhey, Oren Etzioni, Tushar Khot, Ashish Sabharwal, Carissa
  Schoenick, and Oyvind Tafjord.
\newblock Think you have solved question answering? try {ARC}, the {AI2}
  reasoning challenge.
\newblock \emph{arXiv preprint arXiv:1803.05457}, 2018.

\bibitem[Fourrier et~al.(2024)Fourrier, Habib, Lozovskaya, Szafer, and
  Wolf]{fourrier2024openllm}
Cl{\'e}mentine Fourrier, Nathan Habib, Alina Lozovskaya, Konrad Szafer, and
  Thomas Wolf.
\newblock Open llm leaderboard v2.
\newblock
  \url{https://huggingface.co/spaces/open-llm-leaderboard/open_llm_leaderboard},
  2024.

\bibitem[Frantar et~al.(2023)Frantar, Ashkboos, Hoefler, and
  Alistarh]{frantar2023gptq}
Elias Frantar, Saleh Ashkboos, Torsten Hoefler, and Dan Alistarh.
\newblock {GPTQ}: Accurate post-training quantization for generative
  pre-trained transformers.
\newblock In \emph{International Conference on Learning Representations}, 2023.

\bibitem[Gao et~al.(2024)Gao, Hua, Hsu, Shen, and Jin]{gao2024adaptive}
Shangqian Gao, Ting Hua, Yen-Chang Hsu, Yilin Shen, and Hongxia Jin.
\newblock Adaptive rank selections for low-rank approximation of language
  models.
\newblock In \emph{Proceedings of the 2024 Conference of the North American
  Chapter of the Association for Computational Linguistics: Human Language
  Technologies (Volume 1: Long Papers)}, pp.\  227--241. Association for
  Computational Linguistics, 2024.
\newblock \doi{10.18653/v1/2024.naacl-long.13}.
\newblock URL \url{https://aclanthology.org/2024.naacl-long.13/}.

\bibitem[Grattafiori et~al.(2024)]{grattafiori2024llama3}
Aaron Grattafiori et~al.
\newblock The {Llama 3} herd of models.
\newblock \emph{arXiv preprint arXiv:2407.21783}, 2024.

\bibitem[Hendrycks et~al.(2021{\natexlab{a}})Hendrycks, Burns, Basart, Zou,
  Mazeika, Song, and Steinhardt]{hendrycks2021mmlu}
Dan Hendrycks, Collin Burns, Steven Basart, Andy Zou, Mantas Mazeika, Dawn
  Song, and Jacob Steinhardt.
\newblock Measuring massive multitask language understanding.
\newblock In \emph{International Conference on Learning Representations},
  2021{\natexlab{a}}.

\bibitem[Hendrycks et~al.(2021{\natexlab{b}})Hendrycks, Burns, Kadavath, Arora,
  Basart, Tang, Song, and Steinhardt]{hendrycks2021math}
Dan Hendrycks, Collin Burns, Saurav Kadavath, Akul Arora, Steven Basart, Eric
  Tang, Dawn Song, and Jacob Steinhardt.
\newblock Measuring mathematical problem solving with the {MATH} dataset.
\newblock In \emph{International Conference on Learning Representations},
  2021{\natexlab{b}}.
\newblock URL \url{https://openreview.net/forum?id=7Bywt2mQsCe}.

\bibitem[Hsu et~al.(2022)Hsu, Hua, Chang, Lou, Shen, and Jin]{hsu2022fwsvd}
Yen-Chang Hsu, Ting Hua, Sungen Chang, Qian Lou, Yilin Shen, and Hongxia Jin.
\newblock Language model compression with weighted low-rank factorization.
\newblock In \emph{International Conference on Learning Representations}, 2022.
\newblock URL \url{https://openreview.net/forum?id=uPv9Y3gmAI5}.

\bibitem[Jiang et~al.(2023)Jiang, Sablayrolles, Mensch, Bamford, Chaplot,
  de~las Casas, Bressand, Lengyel, Lample, Saulnier, et~al.]{jiang2023mistral}
Albert~Q. Jiang, Alexandre Sablayrolles, Arthur Mensch, Chris Bamford,
  Devendra~Singh Chaplot, Diego de~las Casas, Florian Bressand, Gianna Lengyel,
  Guillaume Lample, Lucile Saulnier, et~al.
\newblock Mistral 7b.
\newblock \emph{arXiv preprint arXiv:2310.06825}, 2023.

\bibitem[Lai et~al.(2017)Lai, Xie, Liu, Yang, and Hovy]{lai2017race}
Guokun Lai, Qizhe Xie, Hanxiao Liu, Yiming Yang, and Eduard Hovy.
\newblock {RACE}: Large-scale {R}e{A}ding comprehension dataset from
  examinations.
\newblock In \emph{Proceedings of the 2017 Conference on Empirical Methods in
  Natural Language Processing}, pp.\  785--794, 2017.
\newblock \doi{10.18653/v1/D17-1082}.

\bibitem[Liu et~al.(2024)Liu, Li, Huang, Yang, Yu, Li, Yin, Liu, Jin, and
  Bai]{liu2024ocrbench}
Yuliang Liu, Zhang Li, Mingxin Huang, Biao Yang, Wenwen Yu, Chunyuan Li,
  Xu-Cheng Yin, Cheng-Lin Liu, Lianwen Jin, and Xiang Bai.
\newblock Ocrbench: on the hidden mystery of ocr in large multimodal models.
\newblock \emph{Science China Information Sciences}, 67\penalty0 (12):\penalty0
  220102, 2024.

\bibitem[Liu et~al.(2026)Liu, Hao, Feng, Chang, Li, and Li]{liu2026lacesvd}
Zhuowen Liu, Longkun Hao, Shiyu Feng, Xiaowen Chang, Ruiqun Li, and Changqun
  Li.
\newblock {LACE-SVD}: Loss-aware svd with cumulative error correction for llm
  compression.
\newblock \emph{arXiv preprint arXiv:2607.03057}, 2026.

\bibitem[Macko \& Bo{\v{z}}a(2026)Macko and Bo{\v{z}}a]{macko2026macko}
Vladim{\'\i}r Macko and Vladim{\'\i}r Bo{\v{z}}a.
\newblock {MACKO}: Sparse matrix-vector multiplication for low sparsity.
\newblock In \emph{Forty-third International Conference on Machine Learning},
  2026.
\newblock URL \url{https://openreview.net/forum?id=ah9xkFXCV6}.

\bibitem[Makhov et~al.(2026{\natexlab{a}})Makhov, Shopkhoev, Zhussip, Ali, and
  Lefkimmiatis]{makhov2026cospadi}
Denis Makhov, Dmitriy Shopkhoev, Magauiya Zhussip, Ammar Ali, and Stamatios
  Lefkimmiatis.
\newblock {CoSpaDi}: Compressing {LLM}s via calibration-guided sparse
  dictionary learning, 2026{\natexlab{a}}.

\bibitem[Makhov et~al.(2026{\natexlab{b}})Makhov, Shopkhoev, Zhussip, Ali,
  Mohammad, and Lefkimmiatis]{makhov2026compot}
Denis Makhov, Dmitriy Shopkhoev, Magauiya Zhussip, Ammar Ali, Baher Mohammad,
  and Stamatios Lefkimmiatis.
\newblock {COMPOT}: Calibration-optimized matrix procrustes orthogonalization
  for transformers compression.
\newblock \emph{arXiv preprint arXiv:2602.15200}, 2026{\natexlab{b}}.
\newblock URL \url{https://arxiv.org/abs/2602.15200}.

\bibitem[Marcus et~al.(1993)Marcus, Santorini, and
  Marcinkiewicz]{marcus1993ptb}
Mitchell~P. Marcus, Beatrice Santorini, and Mary~Ann Marcinkiewicz.
\newblock Building a large annotated corpus of english: The penn treebank.
\newblock \emph{Computational Linguistics}, 19\penalty0 (2):\penalty0 313--330,
  1993.

\bibitem[Martens \& Grosse(2015)Martens and Grosse]{martens2015kfac}
James Martens and Roger Grosse.
\newblock Optimizing neural networks with kronecker-factored approximate
  curvature.
\newblock In \emph{Proceedings of the 32nd International Conference on Machine
  Learning}, volume~37 of \emph{Proceedings of Machine Learning Research}, pp.\
   2408--2417. PMLR, 2015.
\newblock URL \url{https://proceedings.mlr.press/v37/martens15.html}.

\bibitem[Merity et~al.(2016)Merity, Xiong, Bradbury, and
  Socher]{merity2016pointer}
Stephen Merity, Caiming Xiong, James Bradbury, and Richard Socher.
\newblock Pointer sentinel mixture models.
\newblock \emph{arXiv preprint arXiv:1609.07843}, 2016.

\bibitem[{Meta AI}(2024)]{meta2024llama32}
{Meta AI}.
\newblock {Llama 3.2: Revolutionizing Edge AI and Vision with Open,
  Customizable Models}.
\newblock Meta AI, September 2024.
\newblock URL
  \url{https://ai.meta.com/blog/llama-3-2-connect-2024-vision-edge-mobile-devices/}.

\bibitem[Mihaylov et~al.(2018)Mihaylov, Clark, Khot, and
  Sabharwal]{mihaylov2018openbookqa}
Todor Mihaylov, Peter Clark, Tushar Khot, and Ashish Sabharwal.
\newblock Can a suit of armor conduct electricity? a new dataset for open book
  question answering.
\newblock In \emph{Proceedings of the 2018 Conference on Empirical Methods in
  Natural Language Processing}, pp.\  2381--2391. Association for Computational
  Linguistics, 2018.
\newblock \doi{10.18653/v1/D18-1260}.
\newblock URL \url{https://aclanthology.org/D18-1260/}.

\bibitem[Panayotov et~al.(2015)Panayotov, Chen, Povey, and
  Khudanpur]{panayotov2015librispeech}
Vassil Panayotov, Guoguo Chen, Daniel Povey, and Sanjeev Khudanpur.
\newblock Librispeech: an asr corpus based on public domain audio books.
\newblock In \emph{2015 IEEE international conference on acoustics, speech and
  signal processing (ICASSP)}, pp.\  5206--5210. IEEE, 2015.

\bibitem[Paperno et~al.(2016)Paperno, Kruszewski, Lazaridou, Pham, Bernardi,
  Pezzelle, Baroni, Boleda, and Fern{\'a}ndez]{paperno2016lambada}
Denis Paperno, Germ{\'a}n Kruszewski, Angeliki Lazaridou, Ngoc~Quan Pham,
  Raffaella Bernardi, Sandro Pezzelle, Marco Baroni, Gemma Boleda, and Raquel
  Fern{\'a}ndez.
\newblock The {LAMBADA} dataset: Word prediction requiring a broad discourse
  context.
\newblock In \emph{Proceedings of the 54th Annual Meeting of the Association
  for Computational Linguistics}, pp.\  1525--1534, 2016.
\newblock \doi{10.18653/v1/P16-1144}.

\bibitem[Penedo et~al.(2024)Penedo, Kydl{\'{i}}{\v{c}}ek, Ben~Allal, Lozhkov,
  Mitchell, Raffel, von Werra, and Wolf]{penedo2024fineweb}
Guilherme Penedo, Hynek Kydl{\'{i}}{\v{c}}ek, Loubna Ben~Allal, Anton Lozhkov,
  Margaret Mitchell, Colin Raffel, Leandro von Werra, and Thomas Wolf.
\newblock The fineweb datasets: Decanting the web for the finest text data at
  scale.
\newblock \emph{arXiv preprint arXiv:2406.17557}, 2024.

\bibitem[Qi et~al.(2026)Qi, Liu, Wu, Wang, Li, Chen, Chen, Chen, and
  Weng]{qi2026swiftsvd}
Ruoling Qi, Yirui Liu, Xuaner Wu, Xiangyu Wang, Ming Li, Chen Chen, Jian Chen,
  Yin Chen, and Qizhen Weng.
\newblock Swift-{SVD}: Theoretical optimality meets practical efficiency in
  low-rank {LLM} compression.
\newblock In \emph{Forty-third International Conference on Machine Learning},
  2026.
\newblock URL \url{https://openreview.net/forum?id=nAQ4h8FpdM}.

\bibitem[Raffel et~al.(2020)Raffel, Shazeer, Roberts, Lee, Narang, Matena,
  Zhou, Li, and Liu]{raffel2020t5}
Colin Raffel, Noam Shazeer, Adam Roberts, Katherine Lee, Sharan Narang, Michael
  Matena, Yanqi Zhou, Wei Li, and Peter~J. Liu.
\newblock Exploring the limits of transfer learning with a unified text-to-text
  transformer.
\newblock \emph{Journal of Machine Learning Research}, 21\penalty0
  (140):\penalty0 1--67, 2020.

\bibitem[Rein et~al.(2024)Rein, Hou, Stickland, Petty, Pang, Dirani, Michael,
  and Bowman]{rein2024gpqa}
David Rein, Betty~Li Hou, Asa~Cooper Stickland, Jackson Petty, Richard~Yuanzhe
  Pang, Julien Dirani, Julian Michael, and Samuel~R. Bowman.
\newblock {GPQA}: A graduate-level google-proof q\&a benchmark.
\newblock In \emph{First Conference on Language Modeling}, 2024.
\newblock URL \url{https://openreview.net/forum?id=Ti67584b98}.

\bibitem[Rekesh et~al.(2023)Rekesh, Koluguri, Kriman, Majumdar, Noroozi, Huang,
  Hrinchuk, Puvvada, Kumar, Balam, et~al.]{rekesh2023fast}
Dima Rekesh, Nithin~Rao Koluguri, Samuel Kriman, Somshubra Majumdar, Vahid
  Noroozi, He~Huang, Oleksii Hrinchuk, Krishna Puvvada, Ankur Kumar, Jagadeesh
  Balam, et~al.
\newblock Fast conformer with linearly scalable attention for efficient speech
  recognition.
\newblock In \emph{2023 IEEE Automatic Speech Recognition and Understanding
  Workshop (ASRU)}, pp.\  1--8. IEEE, 2023.

\bibitem[Sakaguchi et~al.(2020)Sakaguchi, Le~Bras, Bhagavatula, and
  Choi]{sakaguchi2020winogrande}
Keisuke Sakaguchi, Ronan Le~Bras, Chandra Bhagavatula, and Yejin Choi.
\newblock {WinoGrande}: An adversarial winograd schema challenge at scale.
\newblock In \emph{Proceedings of the AAAI Conference on Artificial
  Intelligence}, volume~34, pp.\  8732--8740, 2020.
\newblock \doi{10.1609/aaai.v34i05.6399}.

\bibitem[Sprague et~al.(2024)Sprague, Ye, Bostrom, Chaudhuri, and
  Durrett]{sprague2024musr}
Zayne Sprague, Xi~Ye, Kaj Bostrom, Swarat Chaudhuri, and Greg Durrett.
\newblock {MuSR}: Testing the limits of chain-of-thought with multistep soft
  reasoning.
\newblock In \emph{The Twelfth International Conference on Learning
  Representations}, 2024.
\newblock URL \url{https://openreview.net/forum?id=jenyYQzue1}.

\bibitem[Suzgun et~al.(2023)Suzgun, Scales, Sch{\"a}rli, Gehrmann, Tay, Chung,
  Chowdhery, Le, Chi, Zhou, and Wei]{suzgun2023bbh}
Mirac Suzgun, Nathan Scales, Nathanael Sch{\"a}rli, Sebastian Gehrmann, Yi~Tay,
  Hyung~Won Chung, Aakanksha Chowdhery, Quoc Le, Ed~Chi, Denny Zhou, and Jason
  Wei.
\newblock Challenging {BIG}-bench tasks and whether chain-of-thought can solve
  them.
\newblock In \emph{Findings of the Association for Computational Linguistics:
  ACL 2023}, pp.\  13003--13051. Association for Computational Linguistics,
  2023.
\newblock \doi{10.18653/v1/2023.findings-acl.824}.
\newblock URL \url{https://aclanthology.org/2023.findings-acl.824/}.

\bibitem[Thoma et~al.(2026)Thoma, Groezinger, Forstenh{\"a}usler, Aghajanzadeh,
  Vemparala, Anagnostopoulos, Mori, Fasfous, Frickenstein,
  Mueller-Gritschneder, and Schlichtmann]{thoma2026lems}
Moritz Thoma, Maximilian Groezinger, Maximilian Forstenh{\"a}usler, Emad
  Aghajanzadeh, Manoj~Rohit Vemparala, Christos Anagnostopoulos, Pierpaolo
  Mori, Nael Fasfous, Alexander Frickenstein, Daniel Mueller-Gritschneder, and
  Ulf Schlichtmann.
\newblock Advancing {SVD}-based {LLM} compression via layer-wise error model
  search.
\newblock In \emph{Forty-third International Conference on Machine Learning},
  Seoul, South Korea, 2026.
\newblock URL \url{https://openreview.net/forum?id=IjIgNPFuCt}.

\bibitem[Touvron et~al.(2023)Touvron, Lavril, Izacard, Martinet, Lachaux,
  Lacroix, Rozi{\`e}re, Goyal, Hambro, Azhar, Rodriguez, Joulin, Grave, and
  Lample]{touvron2023llama}
Hugo Touvron, Thibaut Lavril, Gautier Izacard, Xavier Martinet, Marie-Anne
  Lachaux, Timoth{\'e}e Lacroix, Baptiste Rozi{\`e}re, Naman Goyal, Eric
  Hambro, Faisal Azhar, Aurelien Rodriguez, Armand Joulin, Edouard Grave, and
  Guillaume Lample.
\newblock {LLaMA}: Open and efficient foundation language models.
\newblock \emph{arXiv preprint arXiv:2302.13971}, 2023.

\bibitem[Wang et~al.(2026)Wang, Wang, Li, Ren, and Zhang]{wang2026laser}
Haiyu Wang, Yutong Wang, Leshu Li, Yihui Ren, and Sai~Qian Zhang.
\newblock {LASER}: Loss-aware singular-value decomposition and rank allocation
  for efficient low-precision vision-language models.
\newblock \emph{arXiv preprint arXiv:2606.00573}, 2026.
\newblock URL \url{https://arxiv.org/abs/2606.00573}.

\bibitem[Wang et~al.(2025{\natexlab{a}})Wang, Alam, Wan, Shen, and
  Zhang]{wang2025svdllmv2}
Xin Wang, Samiul Alam, Zhongwei Wan, Hui Shen, and Mi~Zhang.
\newblock {SVD-LLM} v2: Optimizing singular value truncation for large language
  model compression.
\newblock In \emph{Proceedings of the 2025 Conference of the Nations of the
  Americas Chapter of the Association for Computational Linguistics: Human
  Language Technologies (Volume 1: Long Papers)}, pp.\  4287--4296. Association
  for Computational Linguistics, 2025{\natexlab{a}}.
\newblock \doi{10.18653/v1/2025.naacl-long.217}.
\newblock URL \url{https://aclanthology.org/2025.naacl-long.217/}.

\bibitem[Wang et~al.(2025{\natexlab{b}})Wang, Zheng, Wan, and
  Zhang]{wang2025svdllm}
Xin Wang, Yu~Zheng, Zhongwei Wan, and Mi~Zhang.
\newblock {SVD-LLM}: Truncation-aware singular value decomposition for large
  language model compression.
\newblock In \emph{International Conference on Learning Representations},
  2025{\natexlab{b}}.
\newblock URL \url{https://openreview.net/forum?id=LNYIUouhdt}.

\bibitem[Wang et~al.(2024)Wang, Ma, Zhang, Ni, Chandra, Guo, Ren, Arulraj, He,
  Jiang, Li, Ku, Wang, Zhuang, Fan, Yue, and Chen]{wang2024mmlupro}
Yubo Wang, Xueguang Ma, Ge~Zhang, Yuansheng Ni, Abhranil Chandra, Shiguang Guo,
  Weiming Ren, Aaran Arulraj, Xuan He, Ziyan Jiang, Tianle Li, Max Ku, Kai
  Wang, Alex Zhuang, Rongqi Fan, Xiang Yue, and Wenhu Chen.
\newblock {MMLU-Pro}: A more robust and challenging multi-task language
  understanding benchmark.
\newblock In \emph{Advances in Neural Information Processing Systems},
  volume~37, 2024.
\newblock \doi{10.52202/079017-3018}.
\newblock URL
  \url{https://proceedings.neurips.cc/paper_files/paper/2024/hash/ad236edc564f3e3156e1b2feafb99a24-Abstract.html}.
\newblock Datasets and Benchmarks Track.

\bibitem[Welbl et~al.(2017)Welbl, Liu, and Gardner]{welbl2017sciq}
Johannes Welbl, Nelson~F. Liu, and Matt Gardner.
\newblock Crowdsourcing multiple choice science questions.
\newblock In \emph{Proceedings of the 3rd Workshop on Noisy User-generated
  Text}, pp.\  94--106, 2017.
\newblock \doi{10.18653/v1/W17-4413}.

\bibitem[{xAI}(2024)]{xai2024realworldqa}
{xAI}.
\newblock {RealWorldQA}.
\newblock Hugging Face dataset, 2024.
\newblock URL \url{https://huggingface.co/datasets/xai-org/RealworldQA}.

\bibitem[Yang et~al.(2025)Yang, Li, Yang, Zhang, Hui, Zheng, Yu, Gao, Huang,
  Lv, et~al.]{yang2025qwen3}
An~Yang, Anfeng Li, Baosong Yang, Beichen Zhang, Binyuan Hui, Bo~Zheng, Bowen
  Yu, Chang Gao, Chengen Huang, Chenxu Lv, et~al.
\newblock {Qwen3} technical report.
\newblock \emph{arXiv preprint arXiv:2505.09388}, 2025.

\bibitem[Yuan et~al.(2023)Yuan, Shang, Song, Wu, Yan, and Sun]{yuan2023asvd}
Zhihang Yuan, Yuzhang Shang, Yue Song, Qiang Wu, Yan Yan, and Guangyu Sun.
\newblock {ASVD}: Activation-aware singular value decomposition for compressing
  large language models.
\newblock \emph{arXiv preprint arXiv:2312.05821}, 2023.
\newblock URL \url{https://arxiv.org/abs/2312.05821}.

\bibitem[Yue et~al.(2024)Yue, Ni, Zhang, Zheng, Liu, Zhang, Stevens, Jiang,
  Ren, Sun, et~al.]{yue2024mmmu}
Xiang Yue, Yuansheng Ni, Kai Zhang, Tianyu Zheng, Ruoqi Liu, Ge~Zhang, Samuel
  Stevens, Dongfu Jiang, Weiming Ren, Yuxuan Sun, et~al.
\newblock Mmmu: A massive multi-discipline multimodal understanding and
  reasoning benchmark for expert agi.
\newblock In \emph{Proceedings of the IEEE/CVF conference on computer vision
  and pattern recognition}, pp.\  9556--9567, 2024.

\bibitem[Zellers et~al.(2019)Zellers, Holtzman, Bisk, Farhadi, and
  Choi]{zellers2019hellaswag}
Rowan Zellers, Ari Holtzman, Yonatan Bisk, Ali Farhadi, and Yejin Choi.
\newblock {HellaSwag}: Can a machine really finish your sentence?
\newblock In \emph{Proceedings of the 57th Annual Meeting of the Association
  for Computational Linguistics}, pp.\  4791--4800, 2019.
\newblock \doi{10.18653/v1/P19-1472}.

\bibitem[Zhang et~al.(2024)Zhang, Jiang, Zhang, Lin, Guo, Qiu, Zhou, Lu, Chang,
  Qiao, et~al.]{zhang2024mathverse}
Renrui Zhang, Dongzhi Jiang, Yichi Zhang, Haokun Lin, Ziyu Guo, Pengshuo Qiu,
  Aojun Zhou, Pan Lu, Kai-Wei Chang, Yu~Qiao, et~al.
\newblock Mathverse: Does your multi-modal llm truly see the diagrams in visual
  math problems?
\newblock In \emph{European Conference on Computer Vision}, pp.\  169--186.
  Springer, 2024.

\bibitem[Zhou et~al.(2023)Zhou, Lu, Mishra, Brahma, Basu, Luan, Zhou, and
  Hou]{zhou2023ifeval}
Jeffrey Zhou, Tianjian Lu, Swaroop Mishra, Siddhartha Brahma, Sujoy Basu,
  Yi~Luan, Denny Zhou, and Le~Hou.
\newblock Instruction-following evaluation for large language models.
\newblock \emph{arXiv preprint arXiv:2311.07911}, 2023.
\newblock URL \url{https://arxiv.org/abs/2311.07911}.

\end{thebibliography}
\bibliographystyle{iclr2027_conference}

\appendix
\section{Loss Approximation and KFAC Derivation}
\label{app:kfac_derivation}

This section provides the derivation of the loss-aware compression objective
used by MORS. Consider a linear projection
\begin{equation}
    \mathbf{Y}=\mathbf{X}\mathbf{W},
    \qquad
    \mathbf{W}\in\mathbb{R}^{m\times n},
\end{equation}
and let
\begin{equation}
    \mathbf{E}=\widehat{\mathbf{W}}-\mathbf{W}
\end{equation}
denote the perturbation introduced by compression. A second-order Taylor
expansion of the calibration loss around the pretrained weights gives
\begin{equation}
    \Delta\mathcal{L}
    \approx
    \left\langle \mathbf{G}_{W},\mathbf{E}\right\rangle_F
    +
    \frac{1}{2}
    \operatorname{vec}(\mathbf{E})^\top
    \mathbf{H}_{\mathbf{W}}
    \operatorname{vec}(\mathbf{E}),
    \qquad
    \mathbf{G}_{W}=\nabla_{\mathbf{W}}\mathcal{L}.
    \label{eq:app_taylor}
\end{equation}

\subsection{Empirical Fisher Approximation}
\label{app:empirical_fisher}

Let $\mathbf{g}=\partial\mathcal{L}/\partial\mathbf{y}\in\mathbb{R}^{n}$
be the gradient with respect to the output of the projection for one
calibration token with input $\mathbf{x}\in\mathbb{R}^{m}$. The corresponding
weight gradient is
\begin{equation}
    \nabla_{\mathbf{W}}\mathcal{L}
    =
    \mathbf{x}\mathbf{g}^{\top},
    \qquad
    \operatorname{vec}(\nabla_{\mathbf{W}}\mathcal{L})
    =
    \mathbf{g}\otimes\mathbf{x}.
\end{equation}
The empirical Fisher block is therefore
\begin{align}
    \mathbf{F}_{\mathbf{W}}
    &=
    \mathbb{E}
    \left[
        (\mathbf{g}\otimes\mathbf{x})
        (\mathbf{g}\otimes\mathbf{x})^{\top}
    \right]
    \\
    &=
    \mathbb{E}
    \left[
        (\mathbf{g}\mathbf{g}^{\top})
        \otimes
        (\mathbf{x}\mathbf{x}^{\top})
    \right].
\end{align}
Following KFAC~\citep{martens2015kfac}, we approximate the expectation of the
Kronecker product by the product of expectations,
\begin{equation}
    \mathbf{F}_{\mathbf{W}}
    \approx
    \mathbf{B}\otimes\mathbf{A},
    \qquad
    \mathbf{A}=\mathbb{E}[\mathbf{x}\mathbf{x}^{\top}],
    \qquad
    \mathbf{B}=\mathbb{E}[\mathbf{g}\mathbf{g}^{\top}].
    \label{eq:app_kfac}
\end{equation}

Since the empirical second-moment factors can be singular or poorly conditioned,
we use the damped matrices
\begin{equation}
    \mathbf{A}_{\lambda}
    =
    \mathbf{A}+\lambda_x\mathbf{I},
    \qquad
    \mathbf{B}_{\lambda}
    =
    \mathbf{B}+\lambda_g\mathbf{I}.
    \label{eq:app_damped_factors}
\end{equation}
Using
\begin{equation}
    \operatorname{vec}(\mathbf{E})^\top
    (\mathbf{B}_{\lambda}\otimes\mathbf{A}_{\lambda})
    \operatorname{vec}(\mathbf{E})
    =
    \operatorname{tr}
    \left(
        \mathbf{E}^{\top}\mathbf{A}_{\lambda}
        \mathbf{E}\mathbf{B}_{\lambda}
    \right),
\end{equation}
the Taylor approximation becomes
\begin{equation}
    \Delta\mathcal{L}
    \approx
    \left\langle\mathbf{G}_{W},\mathbf{E}\right\rangle_F
    +
    \frac{1}{2}
    \operatorname{tr}
    \left(
        \mathbf{E}^{\top}
        \mathbf{A}_{\lambda}
        \mathbf{E}
        \mathbf{B}_{\lambda}
    \right).
    \label{eq:app_kfac_with_first_order}
\end{equation}

The first-order term preserves the quadratic form of the objective. Defining
\begin{equation}
    \mathbf{W}_{\mathrm{shift}}
    =
    \mathbf{W}
    -
    \mathbf{A}_{\lambda}^{-1}
    \mathbf{G}_{W}
    \mathbf{B}_{\lambda}^{-1},
    \label{eq:app_shifted_target}
\end{equation}
and completing the square gives
\begin{align}
    \Delta\mathcal{L}
    &\approx
    \frac{1}{2}
    \operatorname{tr}
    \left[
        (\widehat{\mathbf{W}}-\mathbf{W}_{\mathrm{shift}})^\top
        \mathbf{A}_{\lambda}
        (\widehat{\mathbf{W}}-\mathbf{W}_{\mathrm{shift}})
        \mathbf{B}_{\lambda}
    \right]
    \nonumber\\
    &\quad
    -
    \frac{1}{2}
    \operatorname{tr}
    \left(
        \mathbf{G}_{W}^{\top}
        \mathbf{A}_{\lambda}^{-1}
        \mathbf{G}_{W}
        \mathbf{B}_{\lambda}^{-1}
    \right).
    \label{eq:app_completed_square}
\end{align}
The second term is independent of $\widehat{\mathbf{W}}$. Thus, retaining the
first-order contribution amounts to replacing the original target
$\mathbf{W}$ by the shifted target $\mathbf{W}_{\mathrm{shift}}$.

The damping in~\eqref{eq:app_damped_factors} can also be interpreted
directly in the original weight coordinates. Expanding the quadratic term,
\begin{align}
    &
    \frac{1}{2}
    \operatorname{tr}
    \left[
        \mathbf{E}^{\top}
        (\mathbf{A}+\lambda_x\mathbf{I})
        \mathbf{E}
        (\mathbf{B}+\lambda_g\mathbf{I})
    \right]
    \nonumber\\
    &=
    \frac{1}{2}
    \operatorname{tr}
    \left(
        \mathbf{E}^{\top}\mathbf{A}\mathbf{E}\mathbf{B}
    \right)
    +
    \frac{\lambda_g}{2}
    \operatorname{tr}
    \left(
        \mathbf{E}^{\top}\mathbf{A}\mathbf{E}
    \right)
    \nonumber\\
    &\quad+
    \frac{\lambda_x}{2}
    \operatorname{tr}
    \left(
        \mathbf{E}^{\top}\mathbf{E}\mathbf{B}
    \right)
    +
    \frac{\lambda_x\lambda_g}{2}
    \|\mathbf{E}\|_F^2.
    \label{eq:app_damping_expansion}
\end{align}
Thus, damping the two KFAC factors introduces both one-sided quadratic
regularization terms and an isotropic Frobenius penalty. In the activation-only
case $\mathbf{B}_{\lambda}=\mathbf{I}$, this reduces to
\begin{equation}
    \frac{1}{2}
    \operatorname{tr}
    \left[
        \mathbf{E}^{\top}
        (\mathbf{A}+\lambda_x\mathbf{I})
        \mathbf{E}
    \right]
    =
    \frac{1}{2} \|\mathbf{A}^{\frac{1}{2}}\mathbf{E}\|_F^2
    +
    \frac{\lambda_x}{2}\|\mathbf{E}\|_F^2,
\end{equation}
which corresponds exactly to Frobenius regularization of the weight
perturbation.

In the experiments, we omit the first-order contribution and use the
second-order surrogate
\begin{equation}
    Q(\mathbf{E})
    =
    \frac{1}{2}
    \operatorname{tr}
    \left(
        \mathbf{E}^{\top}
        \mathbf{A}_{\lambda}
        \mathbf{E}
        \mathbf{B}_{\lambda}
    \right).
    \label{eq:app_kfac_objective}
\end{equation}
This corresponds to treating the pretrained checkpoint as locally close to a
stationary point and avoids shifting the compression target according to a
finite-sample calibration gradient. Setting
$\mathbf{B}_{\lambda}=\mathbf{I}$ removes output-side curvature weighting and
recovers the activation-aware objective governed solely by
$\mathbf{A}_{\lambda}$.
\section{KFAC-SVD Baseline}
\label{app:kfac_svd_details}

To isolate the effect of the sparse dictionary representation from the
loss-aware curvature model itself, we construct a controlled low-rank
counterpart of MORS using the same KFAC statistics and damping. Unlike the
sparse MORS problem, the rank-constrained counterpart admits a closed-form
solution through a two-sided curvature transformation followed by truncated
SVD.

\subsection{Two-sided loss-aware low-rank approximation}

Recall the final MORS loss surrogate from~\eqref{eq:app_kfac_objective},
\begin{equation}
    \mathcal{Q}(\widehat{\mathbf W}-\mathbf W)
    =
    \frac{1}{2}
    \operatorname{tr}
    \left[
        (\widehat{\mathbf W}-\mathbf W)^{\top}
        \mathbf A_{\lambda}
        (\widehat{\mathbf W}-\mathbf W)
        \mathbf B_{\lambda}
    \right].
\end{equation}
KFAC-SVD replaces the sparse dictionary constraint of MORS by a rank
constraint,
\begin{equation}
    \min_{\widehat{\mathbf W}}
    \frac{1}{2}
    \operatorname{tr}
    \left[
        (\widehat{\mathbf W}-\mathbf W)^{\top}
        \mathbf A_{\lambda}
        (\widehat{\mathbf W}-\mathbf W)
        \mathbf B_{\lambda}
    \right]
    \quad
    \text{s.t.}\quad
    \operatorname{rank}(\widehat{\mathbf W})\le r .
    \label{eq:kfac_svd_objective}
\end{equation}

Using the Cholesky decompositions
\begin{equation}
    \mathbf A_{\lambda}=\mathbf L_x\mathbf L_x^{\top},
    \qquad
    \mathbf B_{\lambda}=\mathbf L_g\mathbf L_g^{\top},
\end{equation}
~\Eqref{eq:kfac_svd_objective} is equivalent to
\begin{equation}
    \min_{\operatorname{rank}(\widehat{\mathbf W})\le r}
    \frac{1}{2}
    \left\|
        \mathbf L_x^{\top}
        (\widehat{\mathbf W}-\mathbf W)
        \mathbf L_g
    \right\|_F^2.
    \label{eq:kfac_svd_whitened_objective}
\end{equation}
Define
\begin{equation}
    \widetilde{\mathbf W}
    =
    \mathbf L_x^{\top}\mathbf W\mathbf L_g,
    \qquad
    \widetilde{\widehat{\mathbf W}}
    =
    \mathbf L_x^{\top}\widehat{\mathbf W}\mathbf L_g.
\end{equation}
Because both Cholesky factors are invertible, this transformation preserves
rank and reduces the problem to
\begin{equation}
    \min_{\operatorname{rank}(\widetilde{\widehat{\mathbf W}})\le r}
    \frac{1}{2}
    \left\|
        \widetilde{\widehat{\mathbf W}}-\widetilde{\mathbf W}
    \right\|_F^2.
    \label{eq:kfac_svd_transformed}
\end{equation}

Let
\begin{equation}
    \widetilde{\mathbf W}
    =
    \mathbf U\mathbf\Sigma\mathbf V^{\top}.
\end{equation}
By the Eckart--Young theorem, the optimal rank-$r$ approximation is
\begin{equation}
    \widetilde{\mathbf W}_r
    =
    \mathbf U_r\mathbf\Sigma_r\mathbf V_r^{\top},
\end{equation}
and mapping it back to the original coordinates gives
\begin{equation}
    \boxed{
    \widehat{\mathbf W}_{\mathrm{KFAC\text{-}SVD}}
    =
    \mathbf L_x^{-\top}
    \mathbf U_r\mathbf\Sigma_r\mathbf V_r^{\top}
    \mathbf L_g^{-1}
    }.
    \label{eq:kfac_svd_solution}
\end{equation}

For inference, we store the approximation as two rank-$r$ factors,
\begin{equation}
    \mathbf F_L
    =
    \mathbf L_x^{-\top}
    \mathbf U_r\mathbf\Sigma_r^{1/2},
    \qquad
    \mathbf F_R
    =
    \mathbf\Sigma_r^{1/2}
    \mathbf V_r^{\top}\mathbf L_g^{-1},
\end{equation}
so that
$\widehat{\mathbf W}_{\mathrm{KFAC\text{-}SVD}}=\mathbf F_L\mathbf F_R$.
The stored parameter count is $r(m+n)$ for an $m\times n$ projection. For a
target compression ratio $\mathrm{CR}$, we select the largest integer rank
satisfying
\begin{equation}
    r(m+n)
    \le
    (1-\mathrm{CR})mn .
    \label{eq:kfac_svd_rank_budget}
\end{equation}

\subsection{Relation to MORS}

KFAC-SVD is derived from the same general KFAC loss geometry as MORS but
imposes a different representation constraint. KFAC-SVD restricts the
compressed matrix to a rank-$r$ subspace shared across all output columns,
whereas MORS uses a metric-orthogonal dictionary with sparse coefficients. It
therefore provides a controlled low-rank reference for separating the effect
of the sparse representation from that of curvature-aware weighting.

A further distinction is that KFAC-SVD can retain the full output-side factor
$\mathbf B_{\lambda}$ because the two-sided transformation preserves the
standard truncated-SVD solution. The practical MORS alternating solver uses
the diagonal output-curvature surrogate introduced in
Sec.~\ref{sec:mors_factorization}. Unless stated otherwise, KFAC-SVD uses the
same calibration examples, empirical-Fisher statistics, and damping as the
corresponding MORS experiment.

\section{Metric-Orthogonal Sparse Dictionary Learning}
\label{app:osdl_derivations}

MORS represents a projection as
\begin{equation}
    \widehat{\mathbf W}=\mathbf D\mathbf S,
    \qquad
    \mathbf D\in\mathbb{R}^{m\times k},
    \qquad
    \mathbf S\in\mathbb{R}^{k\times n},
\end{equation}
and starts from the full loss-aware objective
\begin{equation}
    \min_{\mathbf D,\mathbf S}
    \frac{1}{2}
    \operatorname{tr}
    \left[
        (\mathbf D\mathbf S-\mathbf W)^{\top}
        \mathbf A_{\lambda}
        (\mathbf D\mathbf S-\mathbf W)
        \mathbf B_{\lambda}
    \right]
    \quad
    \text{s.t.}\quad
    \mathbf D^{\top}\mathbf A_{\lambda}\mathbf D=\mathbf I_k,
    \qquad
    \mathbf S\in\mathcal S.
    \label{eq:app_mors_general}
\end{equation}
The optimization variables remain in the original weight coordinates. We use
the Cholesky decompositions of the damped curvature factors
\begin{equation}
    \mathbf A_{\lambda}=\mathbf L_x\mathbf L_x^{\top},
    \qquad
    \mathbf B_{\lambda}=\mathbf L_g\mathbf L_g^{\top},
    \label{eq:app_mors_cholesky}
\end{equation}
where $\mathbf L_x$ and $\mathbf L_g$ are lower-triangular. The transformed
quantities below are used only to construct analytical block updates and the
initialization.

\subsection{Dictionary Initialization}

The general objective in \eqref{eq:app_mors_general} is defined using the full
output-side curvature $\mathbf B_\lambda$. The practical MORS solver uses
the diagonal surrogate
\begin{equation}
    \bar{\mathbf B}_{\lambda}
    =
    \operatorname{diag}(\mathbf B_{\lambda})
    =
    \bar{\mathbf L}_{g}\bar{\mathbf L}_{g}^{\top},
    \qquad
    \bar{\mathbf L}_{g}
    =
    \operatorname{diag}(\sqrt{\beta_1},\ldots,\sqrt{\beta_n}).
\end{equation}
We use the same surrogate for dictionary initialization and the subsequent
alternating updates.

We form
\begin{equation}
    \mathbf M_{\mathrm{init}}
    =
    \mathbf L_x^\top
    \mathbf W
    \bar{\mathbf L}_g
    =
    \mathbf U\mathbf\Sigma\mathbf V^\top .
\end{equation}
The initial dictionary is
\begin{equation}
    \mathbf D^{(0)}
    =
    \mathbf L_x^{-\top}\mathbf U_{:,1:k},
\label{eq:app_init_dictionary}
\end{equation}
which satisfies
$(\mathbf D^{(0)})^\top
\mathbf A_\lambda
\mathbf D^{(0)}
=\mathbf I_k$.
Starting from $\mathbf D^{(0)}$, MORS alternates sparse-coding and
dictionary-update steps.

\subsection{Alternating updates}

\subsubsection{Loss-aware sparse coding}
\label{app:per_column_sparse}

For a fixed metric-orthogonal dictionary $\mathbf D$, define
\begin{equation}
    \mathbf Z
    =
    \mathbf D^{\top}\mathbf A_{\lambda}\mathbf W
    \in\mathbb{R}^{k\times n}.
    \label{eq:app_z}
\end{equation}
Using $\mathbf D^{\top}\mathbf A_{\lambda}\mathbf D=\mathbf I_k$, the
coefficient-dependent part of \eqref{eq:app_mors_general} can be completed to
\begin{equation}
    \min_{\mathbf S\in\mathcal S}
    \frac{1}{2}
    \operatorname{tr}
    \left[
        (\mathbf S-\mathbf Z)^{\top}
        (\mathbf S-\mathbf Z)
        \mathbf B_{\lambda}
    \right].
    \label{eq:app_full_b_sparse}
\end{equation}
Without sparsity, the optimum is $\mathbf S=\mathbf Z$. Using the practical diagonal output-side metric introduced above,
the sparse-coding objective then becomes
\begin{equation}
    \mathcal J(\mathbf S\mid\mathbf D)
    =
    \frac{1}{2}
    \sum_{j=1}^{n}
    \beta_j
    \|\mathbf s_j-\mathbf z_j\|_2^2
    +\mathrm{const}.
    \label{eq:app_s_diagonal}
\end{equation}
Under the default per-column constraint
\begin{equation}
    \mathcal S_{\mathrm{col}}
    =
    \left\{
        \mathbf S:\|\mathbf s_j\|_0\le s,\ \forall j
    \right\},
    \label{eq:app_column_budget}
\end{equation}
$\beta_j$ is constant within each output column, so the exact update is
ordinary hard thresholding,
\begin{equation}
    \boxed{
    \mathbf s_j^{\star}=\mathcal H_s(\mathbf z_j)
    }.
    \label{eq:app_column_threshold}
\end{equation}

\subsubsection{Metric-orthogonal dictionary update}
\label{app:dictionary_update}

For consistency with sparse coding, the practical alternating solver uses the
same diagonal surrogate $\overline{\mathbf B}_{\lambda}$ in the dictionary
block. For fixed $\mathbf S$, expanding the resulting objective gives
\begin{align}
    \mathcal J(\mathbf D,\mathbf S)
    &=
    \frac{1}{2}
    \operatorname{tr}
    \left(
        \mathbf S^{\top}
        \mathbf D^{\top}\mathbf A_{\lambda}\mathbf D
        \mathbf S\overline{\mathbf B}_{\lambda}
    \right)
    \nonumber\\
    &\quad-
    \operatorname{tr}
    \left(
        \mathbf D^{\top}
        \mathbf A_{\lambda}\mathbf W
        \overline{\mathbf B}_{\lambda}
        \mathbf S^{\top}
    \right)
    +\mathrm{const}.
\end{align}
The first term is constant under metric orthogonality. Therefore, with
$\widetilde{\mathbf D}=\mathbf L_x^{\top}\mathbf D$, the update reduces to an
orthogonal Procrustes problem. Define
\begin{equation}
    \mathbf R
    =
    \mathbf L_x^{\top}
    \mathbf W
    \overline{\mathbf B}_{\lambda}
    \mathbf S^{\top}
    =
    \mathbf P\mathbf\Sigma_R\mathbf Q^{\top}.
    \label{eq:app_practical_r}
\end{equation}
The global block minimizer is
\begin{equation}
    \boxed{
    \mathbf D^{\star}
    =
    \mathbf L_x^{-\top}\mathbf P\mathbf Q^{\top}
    },
    \label{eq:app_d_solution}
\end{equation}
which preserves
$\mathbf D^{\top}\mathbf A_{\lambda}\mathbf D=\mathbf I_k$. The dictionary
subproblem also admits a Procrustes solution with the full
$\mathbf B_{\lambda}$; using $\overline{\mathbf B}_{\lambda}$ here simply
ensures that both practical block updates optimize the same surrogate.

With the initialization in \eqref{eq:app_init_dictionary}, one iteration is
therefore
\begin{equation}
    \mathbf S^{(t+1)}
    \leftarrow
    \operatorname{SparseCode}(\mathbf D^{(t)}),
    \qquad
    \mathbf D^{(t+1)}
    \leftarrow
    \operatorname{DictUpdate}(\mathbf S^{(t+1)}).
\end{equation}
We repeat these two steps for a fixed number of iterations. In the
implementation, one final sparse-coding update is applied to the returned
dictionary after the last dictionary update.

\subsection{Sparsity granularity}
\label{app:sparsity_ablation}

The per-column constraint used above fixes the same number of non-zero
coefficients in every output column. The diagonal surrogate also permits a
single coefficient budget over the complete projection. Starting from the
dense optimum $\mathbf Z$, setting coefficient $z_{ij}$ to zero increases the
surrogate by
\begin{equation}
    \delta_{ij}
    =
    \frac{\beta_j}{2}z_{ij}^2.
    \label{eq:app_marginal_coefficient}
\end{equation}
For a projection-level budget
\begin{equation}
    \mathcal S_{\mathrm{proj}}
    =
    \left\{\mathbf S:\|\mathbf S\|_0\le K\right\},
    \qquad
    K=sn,
    \label{eq:app_projection_budget}
\end{equation}
the exact minimizer retains the $K$ coefficients with the largest
$\delta_{ij}$ over the complete coefficient matrix. Thus, projection-level
sparsity is more flexible under the local diagonal surrogate, whereas
per-column sparsity enforces a balanced number of atoms for every output
column.

Table~\ref{tab:app_sparsity_granularity} compares the two choices on
Qwen3-0.6B using the same dictionary width, total coefficient budget,
$k/s=2$, and 20 alternating updates. Per-column sparsity gives higher average
accuracy in every tested setting and generally lower perplexity, despite the
projection-level rule being the exact minimizer of the diagonal sparse-coding
proxy under a global coefficient budget. We therefore use per-column sparsity
throughout the main experiments.

\begin{table}[t]
\centering
\caption{Coefficient-sparsity granularity on Qwen3-0.6B.
Per-column and per-projection variants use the same total coefficient budget.
Best result within each allocation setting is shown in \textbf{bold}.}
\label{tab:app_sparsity_granularity}

\resizebox{0.7\textwidth}{!}{%
\renewcommand{\arraystretch}{1.05}

\begin{tabular}{c l l r r r}
\toprule
CR & Projection alloc. & Coeff. sparsity
& Avg. Acc.$\uparrow$
& Wiki. PPL$\downarrow$
& LAMB. PPL$\downarrow$ \\
\midrule

\multirow{4}{*}{0.2}
& \multirow{2}{*}{Uniform}
& Per-column
& \textbf{44.09} & \textbf{61.07} & \textbf{101.67} \\
&
& Per-projection
& 41.56 & 94.28 & 143.25 \\
\cdashline{2-6}
&
\multirow{2}{*}{Dynamic}
& Per-column
& \textbf{46.40} & \textbf{41.22} & \textbf{24.44} \\
&
& Per-projection
& 45.91 & 46.09 & 29.41 \\
\midrule

\multirow{4}{*}{0.3}
& \multirow{2}{*}{Uniform}
& Per-column
& \textbf{37.28} & \textbf{1608.50} & \textbf{397.65} \\
&
& Per-projection
& 36.37 & 2738.38 & 566.00 \\
\cdashline{2-6}
&
\multirow{2}{*}{Dynamic}
& Per-column
& \textbf{44.87} & \textbf{57.56} & \textbf{39.41} \\
&
& Per-projection
& 43.57 & 66.06 & 50.91 \\
\midrule

\multirow{4}{*}{0.4}
& \multirow{2}{*}{Uniform}
& Per-column
& \textbf{32.65} & 12735.48 & \textbf{5653.97} \\
&
& Per-projection
& 31.28 & \textbf{12047.33} & 13093.66 \\
\cdashline{2-6}
&
\multirow{2}{*}{Dynamic}
& Per-column
& \textbf{41.51} & \textbf{94.59} & \textbf{69.38} \\
&
& Per-projection
& 40.76 & 112.77 & 113.50 \\

\bottomrule
\end{tabular}
}
\end{table}
\subsection{Convergence of alternating MORS}
\label{app:convergence}

Once the diagonal surrogate is introduced, the practical alternating solver
minimizes
\begin{equation}
    \mathcal J(\mathbf D,\mathbf S)
    =
    \frac{1}{2}
    \operatorname{tr}
    \left[
        (\mathbf D\mathbf S-\mathbf W)^{\top}
        \mathbf A_{\lambda}
        (\mathbf D\mathbf S-\mathbf W)
        \overline{\mathbf B}_{\lambda}
    \right],
    \label{eq:app_convergence_objective}
\end{equation}
with $\mathbf A_{\lambda}\succ0$ and
$\overline{\mathbf B}_{\lambda}\succ0$.

\paragraph{Proposition 1 (Monotonic descent).}
Let $\{\mathbf D^{(t)},\mathbf S^{(t)}\}_{t\ge0}$ be generated by alternating
the exact sparse-coding update under either $\mathcal S_{\mathrm{col}}$ or
$\mathcal S_{\mathrm{proj}}$ and the Procrustes update in~\eqref{eq:app_d_solution}. Then
\begin{equation}
    \mathcal J(\mathbf D^{(t+1)},\mathbf S^{(t+1)})
    \le
    \mathcal J(\mathbf D^{(t)},\mathbf S^{(t)})
\end{equation}
for every iteration $t$.

\paragraph{Proof.}
For fixed $\mathbf D^{(t)}$, the sparse-coding rule globally minimizes~\eqref{eq:app_s_diagonal} under the selected sparsity set, hence
\begin{equation}
    \mathcal J(\mathbf D^{(t)},\mathbf S^{(t+1)})
    \le
    \mathcal J(\mathbf D^{(t)},\mathbf S^{(t)}).
\end{equation}
For fixed $\mathbf S^{(t+1)}$,~\eqref{eq:app_d_solution} globally solves
the metric-Procrustes subproblem, so
\begin{equation}
    \mathcal J(\mathbf D^{(t+1)},\mathbf S^{(t+1)})
    \le
    \mathcal J(\mathbf D^{(t)},\mathbf S^{(t+1)}).
\end{equation}
Combining the two inequalities proves the result. \hfill$\square$

\paragraph{Corollary 1 (Convergence of objective values).}
The sequence
$\{\mathcal J(\mathbf D^{(t)},\mathbf S^{(t)})\}_{t\ge0}$ converges.

\paragraph{Proof.}
By Proposition~1 the sequence is monotonically non-increasing. Since~\eqref{eq:app_convergence_objective} is non-negative, it is bounded below
and therefore converges. \hfill$\square$

\paragraph{Proposition 2 (Block-coordinate optimality of fixed points).}
Any fixed point $(\mathbf D^{\star},\mathbf S^{\star})$ of the alternating
updates is block-coordinate optimal with respect to the selected sparsity set:
\begin{equation}
    \mathbf S^{\star}
    \in
    \arg\min_{\mathbf S\in\mathcal S}
    \mathcal J(\mathbf D^{\star},\mathbf S),
\end{equation}
\begin{equation}
    \mathbf D^{\star}
    \in
    \arg\min_{\mathbf D^{\top}\mathbf A_{\lambda}\mathbf D=\mathbf I_k}
    \mathcal J(\mathbf D,\mathbf S^{\star}).
\end{equation}
At a fixed point, each exact block update leaves its corresponding variable
unchanged, so each block is globally optimal with the other fixed. This does
not imply global optimality of the jointly non-convex problem or convergence
of the iterates to a unique point; hard-thresholding ties and non-unique
Procrustes solutions can produce equivalent block minimizers.

\section{Dynamic Allocation Details}
\label{app:allocation_details}

MORS separates local factor optimization from model-wide budget allocation.
For every compressible projection, the allocator evaluates a discrete set of
candidate compression ratios using a fast one-step sparse proxy in the full
two-sided KFAC geometry. The resulting loss--storage curves are then combined
under a single model-wide storage budget.

\subsection{Candidate loss--storage curves}
\label{app:allocation_candidates}

For projection
$\mathbf W_i\in\mathbb{R}^{m_i\times n_i}$, let the damped KFAC factors admit
Cholesky decompositions
\begin{equation}
    \mathbf A_{\lambda,i}
    =
    \mathbf L_{x,i}\mathbf L_{x,i}^{\top},
    \qquad
    \mathbf B_{\lambda,i}
    =
    \mathbf L_{g,i}\mathbf L_{g,i}^{\top}.
    \label{eq:app_alloc_cholesky}
\end{equation}
The corresponding local quadratic loss surrogate is
\begin{equation}
    \mathcal Q_i(\mathbf E_i)
    =
    \frac{1}{2}
    \left\|
        \mathbf L_{x,i}^{\top}
        \mathbf E_i
        \mathbf L_{g,i}
    \right\|_F^2.
    \label{eq:app_alloc_metric_identity}
\end{equation}
For allocation, we retain the full output-side factor and form
\begin{equation}
    \mathbf M_i
    =
    \mathbf L_{x,i}^{\top}
    \mathbf W_i
    \mathbf L_{g,i}
    =
    \mathbf U_i\mathbf\Sigma_i\mathbf V_i^{\top}.
    \label{eq:app_alloc_transformed}
\end{equation}
Only one SVD of $\mathbf M_i$ is required for all candidate compression
ratios of projection $i$.

Let $\mathcal G$ denote the candidate grid. For $c\in\mathcal G$, the target
compression ratio together with the fixed $k/s$ ratio determines the
dictionary width $k_i(c)$ and coefficient sparsity $s_i(c)$ using the same
storage accounting as the final compressor. A compressed candidate has
\begin{equation}
    P_i(c)
    =
    m_i k_i(c)
    +
    s_i(c)n_i
    +
    \frac{k_i(c)n_i}{16},
    \label{eq:app_alloc_storage}
\end{equation}
while the uncompressed candidate has $P_i(0)=m_i n_i$.

\paragraph{One-step sparse candidate.}
For a candidate with $k=k_i(c)$, retain the leading $k$ singular directions
and define
\begin{equation}
    \mathbf Z_{i,c}
    =
    \left(
        \mathbf\Sigma_i\mathbf V_i^{\top}
    \right)_{1:k,:},
    \qquad
    \widetilde{\mathbf Z}_{i,c}
    =
    \mathcal H_{s_i(c)}(\mathbf Z_{i,c}),
    \label{eq:app_alloc_coefficients}
\end{equation}
where $\mathcal H_s$ keeps the $s$ largest-magnitude coefficients in every
output column. This gives the transformed candidate approximation
\begin{equation}
    \widehat{\mathbf M}_{i,c}
    =
    (\mathbf U_i)_{:,1:k}
    \widetilde{\mathbf Z}_{i,c}.
\end{equation}
We score it directly under the two-sided KFAC loss geometry,
\begin{equation}
    q_i(c)
    =
    \frac{1}{2}
    \left\|
        \mathbf M_i-
        (\mathbf U_i)_{:,1:k}\widetilde{\mathbf Z}_{i,c}
    \right\|_F^2.
    \label{eq:app_alloc_q}
\end{equation}
Because $(\mathbf U_i)_{:,1:k}$ is orthonormal and
$\widetilde{\mathbf Z}_{i,c}$ is obtained by masking entries of
$\mathbf Z_{i,c}=(\mathbf U_i)_{:,1:k}^{\top}\mathbf M_i$, this reduces to
\begin{equation}
    \boxed{
    q_i(c)
    =
    \frac{1}{2}
    \left(
        \|\mathbf M_i\|_F^2
        -
        \|\widetilde{\mathbf Z}_{i,c}\|_F^2
    \right)
    }.
    \label{eq:app_alloc_fast_q}
\end{equation}
Thus all candidate scores are obtained from one curvature-weighted SVD per
projection, without running the iterative MORS solver for every candidate.
The thresholded transformed coefficients are used only to score candidate
budgets and are not returned as the deployed coefficient matrix. Once local
compression ratios are selected, every projection is compressed with the full
alternating MORS solver from Appendix~\ref{app:osdl_derivations}.

Equivalently, if $\sigma_{i,r}$ is the $r$-th singular value and $v_{i,jr}$
the corresponding element of $\mathbf V_i$, then
\begin{equation}
    q_i(c)
    =
    \frac{1}{2}
    \left[
        \|\mathbf M_i\|_F^2
        -
        \sum_{j=1}^{n_i}
        \operatorname{TopSum}_{s_i(c)}
        \left(
            \left\{
                \sigma_{i,r}^2v_{i,jr}^2
            \right\}_{r=1}^{k_i(c)}
        \right)
    \right],
    \label{eq:app_alloc_fast_scalar}
\end{equation}
where $\operatorname{TopSum}_s$ returns the sum of the $s$ largest entries.

\paragraph{Relation to the COMPOT allocator.}
The COMPOT allocator~\citep{makhov2026compot} uses a spectral proxy derived
from the original weight matrix and then applies a discrete model-wide
budget-allocation procedure. MORS retains the candidate grid, storage
accounting, and one-SVD-per-projection structure, but replaces the original
spectral score by the sparse candidate loss in~\eqref{eq:app_alloc_q}. The resulting proxy accounts jointly for the
two-sided KFAC geometry, the candidate dictionary width, and coefficient
sparsity.

Together with its storage cost, each valid candidate defines a point
\begin{equation}
    \Gamma_i
    =
    \left\{
        \bigl(P_i(c),q_i(c),c\bigr):c\in\mathcal G
    \right\}
    \label{eq:app_loss_storage_curve}
\end{equation}
on the projection-specific loss--storage curve. Candidates resolving to the
same storage cost are deduplicated by keeping the one with the smallest
predicted loss, and the remaining points are sorted from cheapest to most
expensive.

\subsection{Global budget allocation}
\label{app:marginal_allocation}

For target model-wide compression ratio $\rho$, the available storage is
\begin{equation}
    P_{\mathrm{budget}}
    =
    (1-\rho)\sum_i m_i n_i.
    \label{eq:app_global_budget_model}
\end{equation}
We initialize every projection at the cheapest point on its loss--storage
curve. If $c$ is the current candidate for projection $i$ and $c'$ is the next
more expensive candidate, the upgrade requires
\begin{equation}
    \Delta P_i=P_i(c')-P_i(c)
\end{equation}
and provides predicted loss reduction
\begin{equation}
    \Delta q_i=q_i(c)-q_i(c').
\end{equation}
We rank feasible upgrades by marginal utility
\begin{equation}
    \eta_i(c\rightarrow c')
    =
    \frac{q_i(c)-q_i(c')}{P_i(c')-P_i(c)}.
    \label{eq:app_alloc_gain}
\end{equation}
At each step, the feasible upgrade with the largest $\eta_i$ is selected until
no further candidate fits within the remaining budget. This is a greedy
approximation to the discrete global allocation problem.

\begin{algorithm}[h]
\caption{MORS loss-aware dynamic allocation}
\label{alg:mors_allocation}
\begin{algorithmic}[1]
\Require Projection weights $\{\mathbf W_i\}$,
         KFAC factors $\{\mathbf A_{\lambda,i},\mathbf B_{\lambda,i}\}$,
         target global compression $\rho$,
         candidate grid $\mathcal G$,
         fixed ratio $\gamma=k/s$
\Ensure Local compression ratios $\{c_i^{\star}\}$
\For{each compressible projection $i$}
    \State $\mathbf L_{x,i}\mathbf L_{x,i}^{\top}
           \gets\mathbf A_{\lambda,i}$
    \State $\mathbf L_{g,i}\mathbf L_{g,i}^{\top}
           \gets\mathbf B_{\lambda,i}$
    \State $\mathbf M_i
           \gets\mathbf L_{x,i}^{\top}\mathbf W_i\mathbf L_{g,i}$
    \State $\mathbf M_i
           \gets\mathbf U_i\mathbf\Sigma_i\mathbf V_i^{\top}$
           \Comment{one SVD per projection}
    \State $e_i\gets\|\mathbf M_i\|_F^2$, $\Gamma_i\gets\varnothing$
    \For{each $c\in\mathcal G$}
        \If{$c=0$}
            \State add $(c,m_i n_i,0)$ to $\Gamma_i$
            \State \textbf{continue}
        \EndIf
        \State $(k,s,p)\gets\Call{ResolveKS}{c,\gamma,m_i,n_i}$
        \If{$k<1$ \textbf{or} $k>\min(m_i,n_i)$}
            \State \textbf{continue}
        \EndIf
        \State $\mathbf Z\gets
               (\mathbf\Sigma_i\mathbf V_i^{\top})_{1:k,:}$
        \State $\widetilde{\mathbf Z}\gets\mathcal H_s(\mathbf Z)$
        \State $q\gets\frac{1}{2}
               \left(e_i-\|\widetilde{\mathbf Z}\|_F^2\right)$
        \State add $(c,p,q)$ to $\Gamma_i$
    \EndFor
    \State deduplicate $\Gamma_i$ by storage, retaining the minimum-$q$ candidate
    \State sort $\Gamma_i$ from cheapest to most expensive
    \State $a_i\gets1$ \Comment{cheapest operating point}
\EndFor
\State $P_{\mathrm{budget}}\gets(1-\rho)\sum_i m_i n_i$
\State $P_{\mathrm{used}}\gets\sum_i P_i(a_i)$
\While{a feasible upgrade exists}
    \For{each projection $i$ with a next point on $\Gamma_i$}
        \State $\Delta P_i\gets P_i(a_i+1)-P_i(a_i)$
        \State $\eta_i\gets
               \bigl(q_i(a_i)-q_i(a_i+1)\bigr)/\Delta P_i$
    \EndFor
    \State $i^{\star}\gets
           \arg\max_{i:\,P_{\mathrm{used}}+\Delta P_i\le P_{\mathrm{budget}}}
           \eta_i$
    \If{no feasible $i^{\star}$ exists}
        \State \textbf{break}
    \EndIf
    \State $P_{\mathrm{used}}\gets
           P_{\mathrm{used}}+\Delta P_{i^{\star}}$
    \State $a_{i^{\star}}\gets a_{i^{\star}}+1$
\EndWhile
\State \Return $c_i^{\star}\gets\Gamma_i[a_i].c$ for all $i$
\end{algorithmic}
\end{algorithm}

\section{Inference Complexity and Storage Cost}
\label{app:inference_complexity}

Consider a projection
$\mathbf W\in\mathbb R^{m\times n}$ compressed as
$\widehat{\mathbf W}=\mathbf D\mathbf S$, where
$\mathbf D\in\mathbb R^{m\times k}$ and each column of
$\mathbf S\in\mathbb R^{k\times n}$ contains $s$ non-zero coefficients.
For one input vector $\mathbf x$, MORS evaluates
\begin{equation}
    \mathbf x\widehat{\mathbf W}
    =
    (\mathbf x\mathbf D)\mathbf S .
\end{equation}
The dense multiplication by $\mathbf D$ requires
$\mathcal O(mk)$ operations, while multiplication by the sparse
$\mathbf S$ requires $\mathcal O(sn)$. Therefore,
\begin{equation}
    C_{\mathrm{MORS}}
    =
    \mathcal O(mk+sn).
\end{equation}

Let $\gamma=k/s$ and let $\rho$ denote the target compression ratio. Ignoring support
metadata, the retained numerical parameter budget is
$(1-\rho)mn$, so
\begin{equation}
    mk+sn
    =
    k\left(m+\frac{n}{\gamma}\right)
    =
    (1-\rho)mn .
\end{equation}
For an SVD factorization of rank $r$ at the same compression ratio,
\begin{equation}
    r(m+n)
    =
    (1-\rho)mn .
\end{equation}
Hence MORS and SVD have the same ideal arithmetic complexity at matched
compression,
\begin{equation}
    C_{\mathrm{MORS}}
    =
    C_{\mathrm{SVD}}
    =
    \mathcal O\!\left((1-\rho)mn\right).
\end{equation}

Our reported compression ratio additionally accounts for the binary support
mask of $\mathbf S$. With FP16 dictionary and coefficient values, the
FP16-equivalent MORS storage is
\begin{equation}
    P_{\mathrm{MORS}}
    =
    mk+sn+\frac{kn}{16}.
\end{equation}
Therefore, at target compression ratio $\rho$,
\begin{equation}
    k
    =
    \frac{(1-\rho)mn}
    {m+n/\gamma+n/16},
\end{equation}
and the numerical multiply--accumulate count is
\begin{equation}
    mk+sn
    =
    (1-\rho)mn
    \frac{m+n/\gamma}
         {m+n/\gamma+n/16}.
\end{equation}
The small difference from $(1-\rho)mn$ arises because part of the reported
storage budget is occupied by support metadata rather than numerical values.

These expressions describe theoretical arithmetic complexity rather than
wall-clock latency. Sparse execution additionally depends on memory traffic,
kernel efficiency, batching, and operator fusion; we therefore evaluate
end-to-end inference latency directly on the target hardware.
\section{Implementation Hyperparameters}
\label{app:implementation}

Unless stated otherwise, we use the same MORS hyperparameters across all
models and compression ratios. The default configuration is summarized in
Table~\ref{tab:app_hyperparameters}.

\begin{table}[t]
\centering
\caption{Default MORS hyperparameters.}
\label{tab:app_hyperparameters}
\setlength{\tabcolsep}{6pt}
\renewcommand{\arraystretch}{1.05}
\begin{tabular}{l c}
\toprule
Hyperparameter & Value \\
\midrule
Dictionary-to-sparsity ratio $k/s$ & 2 \\
Coefficient sparsity & Per-column \\
Alternating updates & 20 \\
Local damping & $10^{-4}$ \\
Allocator damping & $10^{-6}$ \\
Candidate CR step & $0.01$ \\
Candidate CR range & $[0,0.99]$ \\
\bottomrule
\end{tabular}
\end{table}
%
%

\section{Full Experimental Results}
\label{app:full_results}

This appendix provides the complete task-level results underlying the compact
comparisons in the main paper. We first report the COMPOT-style evaluation
used for the controlled factorization comparison, followed by additional
reasoning and instruction-following benchmarks. We then expand the LEMS-style
comparison using its complete evaluation suite and conclude with complementary
cross-paper comparisons to recent SVD-based methods and results on speech and
vision--language models.

\subsection{Full COMPOT-Style Evaluation}
\label{app:full_compot_metrics}

Tables~\ref{tab:app_compot_small} and~\ref{tab:app_compot_large} provide the
complete task-level results under the COMPOT-style evaluation protocol,
extending Table~\ref{tab:main_compot} with SVD-LLM and the controlled
KFAC-SVD baseline from Appendix~\ref{app:kfac_svd_details}.
SVD-LLM and KFAC-SVD use a uniform projection-wise compression ratio,
whereas $\dagger$ denotes uniform allocation for COMPOT and MORS.
Unmarked COMPOT and MORS use their respective dynamic allocation strategies.
All reproduced methods use the same calibration and evaluation setup.
Accuracy metrics are reported in percent. Bold marks the best compressed
result within each model and compression ratio for average accuracy and
perplexity.

\begin{table*}[t]
\centering
\caption{
Full COMPOT-style evaluation on Llama3.2-1B and Qwen3-0.6B.
Accuracy metrics are reported in percent.
}
\label{tab:app_compot_small}
\scriptsize
\setlength{\tabcolsep}{2.35pt}
\renewcommand{\arraystretch}{1.04}
\begin{tabular}{l c rrrrrrrr r rr}
\toprule
Method & CR &
PIQA & Hella. & LAMB. & ARC-e & ARC-c & SciQ & RACE & MMLU &
Avg.$\uparrow$ & Wiki.$\downarrow$ & LAMB. PPL$\downarrow$ \\
\midrule

\textit{Llama3.2-1B} & -- &
74.53 & 63.66 & 62.95 & 60.47 & 36.20 & 88.30 & 37.79 & 37.00 &
57.61 & 11.57 & 5.73 \\
\midrule

SVD-LLM & 0.2 &
62.13 & 36.43 & 24.43 & 36.03 & 25.09 & 64.90 & 29.00 & 22.98 &
37.62 & 169.00 & 170.00 \\
KFAC-SVD & 0.2 &
63.87 & 40.11 & 30.58 & 38.30 & 23.12 & 72.50 & 30.24 & 23.02 &
40.22 & 44.84 & 58.92 \\
COMPOT$^\dagger$ & 0.2 &
69.70 & 52.09 & 42.09 & 49.87 & 30.20 & 81.80 & 33.88 & 28.46 &
48.51 & 24.67 & 20.62 \\
MORS$^\dagger$ & 0.2 &
69.91 & 51.66 & 43.74 & 50.80 & 28.58 & 83.40 & 33.68 & 24.17 &
48.24 & 20.69 & 16.39 \\
COMPOT & 0.2 &
70.62 & 54.57 & 47.64 & 52.48 & 31.14 & 81.60 & 35.69 & 26.70 &
50.06 & 20.71 & 13.97 \\
MORS & 0.2 &
72.47 & 56.17 & 53.27 & 58.50 & 32.68 & 87.90 & 35.41 & 23.74 &
\textbf{52.52} & \textbf{15.85} & \textbf{9.42} \\

\midrule

SVD-LLM & 0.3 &
55.65 & 30.06 & 9.10 & 30.47 & 21.50 & 45.90 & 25.83 & 23.23 &
30.22 & 590.00 & 2470.00 \\
KFAC-SVD & 0.3 &
59.09 & 33.41 & 16.51 & 32.20 & 21.25 & 63.90 & 26.03 & 23.07 &
34.43 & 118.13 & 392.84 \\
COMPOT$^\dagger$ & 0.3 &
64.20 & 41.04 & 27.50 & 39.81 & 26.02 & 73.20 & 31.39 & 23.50 &
40.83 & 55.30 & 84.25 \\
MORS$^\dagger$ & 0.3 &
64.69 & 42.93 & 33.07 & 40.53 & 26.37 & 77.20 & 30.33 & 23.42 &
42.32 & 36.77 & 42.68 \\
COMPOT & 0.3 &
67.03 & 46.79 & 37.90 & 47.14 & 27.05 & 77.30 & 33.11 & 23.78 &
45.01 & 35.68 & 32.35 \\
MORS & 0.3 &
69.75 & 49.26 & 45.31 & 52.53 & 28.24 & 83.20 & 32.34 & 24.61 &
\textbf{48.16} & \textbf{22.67} & \textbf{15.01} \\

\midrule

SVD-LLM & 0.4 &
51.80 & 27.25 & 1.26 & 26.85 & 22.87 & 32.30 & 24.40 & 22.97 &
26.21 & 1580.00 & 33000.00 \\
KFAC-SVD & 0.4 &
56.58 & 29.81 & 9.16 & 29.84 & 20.99 & 52.50 & 25.45 & 22.97 &
30.91 & 309.09 & 1752.02 \\
COMPOT$^\dagger$ & 0.4 &
57.02 & 31.05 & 7.86 & 31.65 & 22.10 & 53.00 & 26.99 & 23.06 &
31.59 & 284.45 & 2154.54 \\
MORS$^\dagger$ & 0.4 &
59.03 & 34.01 & 16.77 & 32.66 & 22.18 & 66.20 & 27.94 & 22.94 &
35.22 & 99.79 & 325.93 \\
COMPOT & 0.4 &
62.89 & 37.51 & 21.31 & 37.96 & 25.26 & 62.40 & 30.62 & 22.97 &
37.62 & 129.28 & 195.41 \\
MORS & 0.4 &
64.64 & 40.89 & 32.60 & 44.28 & 24.66 & 78.20 & 30.62 & 22.94 &
\textbf{42.35} & \textbf{44.01} & \textbf{44.83} \\

\midrule
\textit{Qwen3-0.6B} & -- &
67.46 & 47.37 & 40.03 & 55.56 & 34.30 & 83.50 & 33.68 & 40.22 &
50.27 & 26.14 & 24.76 \\
\midrule

SVD-LLM & 0.2 &
56.96 & 32.97 & 12.61 & 33.59 & 24.83 & 54.90 & 29.47 & 26.14 &
33.94 & 3130.00 & 7270.00 \\
KFAC-SVD & 0.2 &
59.14 & 35.12 & 20.34 & 33.08 & 23.72 & 60.20 & 32.92 & 27.60 &
36.52 & 3286.08 & 980.01 \\
COMPOT$^\dagger$ & 0.2 &
62.24 & 40.62 & 15.89 & 41.29 & 29.61 & 70.80 & 33.01 & 26.29 &
39.97 & 1391.85 & 423.69 \\
MORS$^\dagger$ & 0.2 &
63.28 & 41.77 & 25.69 & 45.96 & 29.27 & 79.70 & 34.16 & 32.90 &
44.09 & 61.07 & 101.67 \\
COMPOT & 0.2 &
61.15 & 42.58 & 20.63 & 42.85 & 28.84 & 74.00 & 32.34 & 24.93 &
40.92 & 70.35 & 192.69 \\
MORS & 0.2 &
65.83 & 43.57 & 43.08 & 47.69 & 28.67 & 78.20 & 31.29 & 32.86 &
\textbf{46.40} & \textbf{41.22} & \textbf{24.44} \\

\midrule

SVD-LLM & 0.3 &
52.18 & 29.00 & 8.71 & 28.20 & 23.81 & 42.10 & 29.09 & 24.43 &
29.69 & 19100.00 & 134000.00 \\
KFAC-SVD & 0.3 &
57.62 & 31.09 & 11.68 & 30.68 & 21.76 & 50.60 & 31.00 & 23.92 &
32.29 & 6989.99 & 24430.66 \\
COMPOT$^\dagger$ & 0.3 &
58.22 & 34.84 & 13.62 & 34.05 & 27.05 & 59.90 & 31.67 & 26.26 &
35.70 & 3098.15 & 3551.39 \\
MORS$^\dagger$ & 0.3 &
59.03 & 37.41 & 19.89 & 37.92 & 25.60 & 59.00 & 30.72 & 28.64 &
37.28 & 1608.50 & 397.65 \\
COMPOT & 0.3 &
61.26 & 38.26 & 20.76 & 40.49 & 27.13 & 65.20 & 32.73 & 27.18 &
39.13 & 245.34 & 382.29 \\
MORS & 0.3 &
64.36 & 40.50 & 40.15 & 47.77 & 29.44 & 78.00 & 31.67 & 27.09 &
\textbf{44.87} & \textbf{57.56} & \textbf{39.41} \\

\midrule

SVD-LLM & 0.4 &
53.32 & 26.94 & 3.80 & 26.52 & 23.89 & 32.50 & 25.36 & 23.58 &
26.99 & 72400.00 & 5420000.00 \\
KFAC-SVD & 0.4 &
50.76 & 27.61 & 4.95 & 25.63 & 24.15 & 36.00 & 26.89 & 24.47 &
27.56 & 17024.48 & 1429645.18 \\
COMPOT$^\dagger$ & 0.4 &
54.52 & 29.71 & 8.36 & 28.83 & 23.55 & 44.30 & 28.33 & 23.49 &
30.14 & 6718.34 & 119228.28 \\
MORS$^\dagger$ & 0.4 &
54.84 & 32.31 & 14.54 & 30.72 & 23.21 & 51.20 & 29.00 & 25.40 &
32.65 & 12735.48 & 5653.97 \\
COMPOT & 0.4 &
56.86 & 32.74 & 17.48 & 31.73 & 25.09 & 57.40 & 31.20 & 24.70 &
34.65 & 3824.49 & 4986.30 \\
MORS & 0.4 &
60.88 & 36.28 & 40.15 & 38.47 & 25.94 & 73.20 & 30.33 & 26.79 &
\textbf{41.51} & \textbf{94.59} & \textbf{69.38} \\

\bottomrule
\end{tabular}
\end{table*}

\begin{table*}[t]
\centering
\caption{
Full COMPOT-style evaluation on Llama3-8B and Qwen3-8B.
Accuracy metrics are reported in percent.
}
\label{tab:app_compot_large}
\scriptsize
\setlength{\tabcolsep}{2.35pt}
\renewcommand{\arraystretch}{1.04}
\begin{tabular}{l c rrrrrrrr r rr}
\toprule
Method & CR &
PIQA & Hella. & LAMB. & ARC-e & ARC-c & SciQ & RACE & MMLU &
Avg.$\uparrow$ & Wiki.$\downarrow$ & LAMB. PPL$\downarrow$ \\
\midrule

\textit{Llama3-8B} & -- &
80.69 & 79.13 & 75.57 & 77.69 & 53.50 & 93.90 & 40.29 & 62.15 &
70.36 & 7.26 & 3.09 \\
\midrule

SVD-LLM & 0.2 &
71.06 & 58.37 & 59.25 & 55.51 & 33.96 & 86.40 & 35.50 & 32.62 &
54.08 & 40.70 & 10.90 \\
KFAC-SVD & 0.2 &
72.69 & 57.60 & 53.23 & 55.81 & 29.69 & 87.20 & 37.99 & 33.86 &
53.51 & 24.59 & 11.01 \\
COMPOT$^\dagger$ & 0.2 &
77.75 & 72.68 & 69.36 & 71.00 & 44.45 & 89.80 & 40.96 & 50.14 &
64.52 & 12.70 & 5.20 \\
MORS$^\dagger$ & 0.2 &
78.94 & 71.78 & 71.61 & 70.24 & 42.92 & 91.40 & 40.48 & 49.67 &
64.63 & 11.16 & 4.07 \\
COMPOT & 0.2 &
78.02 & 73.51 & 70.50 & 71.34 & 45.31 & 91.00 & 40.10 & 52.42 &
65.28 & 12.15 & 4.61 \\
MORS & 0.2 &
79.82 & 74.47 & 75.80 & 76.09 & 47.70 & 92.10 & 41.05 & 56.35 &
\textbf{67.92} & \textbf{9.51} & \textbf{3.25} \\

\midrule

SVD-LLM & 0.3 &
65.78 & 46.40 & 38.06 & 41.88 & 27.65 & 70.00 & 31.77 & 27.15 &
43.58 & 147.00 & 60.90 \\
KFAC-SVD & 0.3 &
66.54 & 45.35 & 29.52 & 41.92 & 25.85 & 78.70 & 32.82 & 23.10 &
42.98 & 54.67 & 65.01 \\
COMPOT$^\dagger$ & 0.3 &
74.37 & 64.64 & 60.92 & 61.03 & 38.05 & 87.10 & 38.56 & 38.91 &
57.95 & 20.90 & 8.48 \\
MORS$^\dagger$ & 0.3 &
74.32 & 63.68 & 63.48 & 59.93 & 33.79 & 88.50 & 38.95 & 36.03 &
57.34 & 16.93 & 6.35 \\
COMPOT & 0.3 &
76.55 & 67.23 & 64.31 & 69.36 & 41.55 & 90.10 & 38.37 & 39.82 &
60.91 & 17.42 & 6.56 \\
MORS & 0.3 &
77.58 & 69.77 & 72.00 & 73.32 & 43.77 & 91.20 & 40.10 & 47.97 &
\textbf{64.46} & \textbf{12.22} & \textbf{3.79} \\

\midrule

SVD-LLM & 0.4 &
60.28 & 34.50 & 11.43 & 32.37 & 24.49 & 44.20 & 25.74 & 23.05 &
32.01 & 549.00 & 1300.00 \\
KFAC-SVD & 0.4 &
60.12 & 35.82 & 10.95 & 32.66 & 22.44 & 59.60 & 29.19 & 23.03 &
34.23 & 151.67 & 574.32 \\
COMPOT$^\dagger$ & 0.4 &
68.23 & 51.42 & 38.75 & 46.93 & 30.97 & 75.40 & 34.35 & 27.87 &
46.74 & 62.06 & 41.67 \\
MORS$^\dagger$ & 0.4 &
69.10 & 50.74 & 41.82 & 44.57 & 27.82 & 79.30 & 34.74 & 24.72 &
46.60 & 38.96 & 24.11 \\
COMPOT & 0.4 &
70.95 & 55.84 & 44.94 & 56.61 & 33.45 & 85.40 & 36.56 & 29.64 &
51.67 & 42.97 & 21.68 \\
MORS & 0.4 &
74.10 & 60.76 & 59.01 & 63.34 & 34.56 & 88.50 & 37.89 & 37.04 &
\textbf{56.90} & \textbf{19.79} & \textbf{7.13} \\

\midrule
\textit{Qwen3-8B} & -- &
77.69 & 74.94 & 64.08 & 80.68 & 56.74 & 95.70 & 40.86 & 72.95 &
70.45 & 12.22 & 4.58 \\
\midrule

SVD-LLM & 0.2 &
73.83 & 63.91 & 62.18 & 68.69 & 45.73 & 90.10 & 40.48 & 54.73 &
62.46 & 20.60 & 6.40 \\
KFAC-SVD & 0.2 &
71.60 & 60.00 & 57.11 & 60.40 & 38.74 & 87.90 & 41.24 & 51.32 &
58.54 & 21.15 & 7.81 \\
COMPOT$^\dagger$ & 0.2 &
75.46 & 72.19 & 62.53 & 70.71 & 48.98 & 92.40 & 42.87 & 66.04 &
66.40 & 15.92 & 5.66 \\
MORS$^\dagger$ & 0.2 &
77.53 & 72.28 & 65.77 & 79.38 & 54.01 & 94.90 & 40.38 & 68.67 &
69.12 & \textbf{13.67} & 4.46 \\
COMPOT & 0.2 &
76.93 & 73.13 & 62.29 & 72.81 & 50.77 & 94.50 & 40.10 & 66.86 &
67.17 & 15.30 & 5.52 \\
MORS & 0.2 &
76.93 & 71.70 & 67.67 & 79.76 & 56.23 & 95.10 & 41.82 & 68.81 &
\textbf{69.75} & 14.42 & \textbf{4.17} \\

\midrule

SVD-LLM & 0.3 &
70.35 & 55.22 & 53.77 & 59.26 & 37.12 & 87.20 & 38.37 & 44.82 &
55.76 & 27.40 & 10.70 \\
KFAC-SVD & 0.3 &
68.44 & 51.67 & 45.14 & 49.37 & 31.40 & 84.40 & 38.76 & 39.14 &
51.04 & 27.92 & 17.72 \\
COMPOT$^\dagger$ & 0.3 &
75.03 & 65.93 & 62.45 & 66.33 & 44.20 & 90.10 & 42.11 & 58.20 &
63.04 & 18.44 & 6.25 \\
MORS$^\dagger$ & 0.3 &
73.34 & 62.48 & 62.97 & 67.13 & 44.71 & 92.70 & 39.52 & 56.67 &
62.44 & 18.44 & 5.64 \\
COMPOT & 0.3 &
76.12 & 68.77 & 64.02 & 71.17 & 47.87 & 93.10 & 42.39 & 59.74 &
65.40 & 17.59 & 5.30 \\
MORS & 0.3 &
75.73 & 67.33 & 66.66 & 79.04 & 51.37 & 94.20 & 44.11 & 63.85 &
\textbf{67.79} & \textbf{17.08} & \textbf{4.52} \\

\midrule

SVD-LLM & 0.4 &
66.27 & 44.58 & 37.90 & 45.03 & 28.07 & 77.30 & 35.31 & 29.01 &
45.44 & 43.00 & 35.90 \\
KFAC-SVD & 0.4 &
63.98 & 43.17 & 30.02 & 39.31 & 25.09 & 75.70 & 36.46 & 25.36 &
42.39 & 42.63 & 70.77 \\
COMPOT$^\dagger$ & 0.4 &
70.89 & 56.40 & 54.71 & 53.66 & 34.90 & 84.30 & 38.66 & 44.35 &
54.73 & 25.32 & 9.82 \\
MORS$^\dagger$ & 0.4 &
70.18 & 53.25 & 52.88 & 50.63 & 32.42 & 83.00 & 38.66 & 45.22 &
53.28 & 24.74 & 10.40 \\
COMPOT & 0.4 &
72.52 & 60.28 & 61.83 & 60.69 & 41.89 & 88.30 & 40.19 & 46.32 &
59.00 & 22.79 & \textbf{6.42} \\
MORS & 0.4 &
73.45 & 60.24 & 59.21 & 71.59 & 44.97 & 90.40 & 41.63 & 54.66 &
\textbf{62.02} & \textbf{21.54} & 8.78 \\

\bottomrule
\end{tabular}
\end{table*}

The controlled low-rank baselines show that the improvement is not explained
only by incorporating curvature information. KFAC-SVD uses the same
loss-aware KFAC geometry as MORS but retains a rank-constrained
representation, whereas MORS combines the curvature metric with sparse
dictionary coefficients. Across the four models, the sparse formulations
provide substantially better quality than both SVD-LLM and KFAC-SVD,
particularly as compression increases. Dynamic MORS further improves over
its uniformly allocated counterpart in average accuracy at nearly all
settings.

\subsection{Recent Reasoning and Instruction-Following Benchmarks}
\label{app:recent_benchmarks}

We additionally evaluate MORS using the Open LLM Leaderboard v2
suite~\citep{fourrier2024openllm}, comprising
BBH~\citep{suzgun2023bbh},
GPQA~\citep{rein2024gpqa},
IFEval~\citep{zhou2023ifeval},
MATH-Hard~\citep{hendrycks2021math},
MMLU-Pro~\citep{wang2024mmlupro}, and
MuSR~\citep{sprague2024musr}.
MATH-Hard corresponds to the level-5 subset of the MATH benchmark.
These tasks complement the conventional zero-shot suite with more challenging
reasoning, mathematical problem solving, scientific knowledge, and
instruction-following evaluation. All metrics are reported in percent.

\begin{table*}[t]
\centering
\caption{
MORS on recent reasoning and instruction-following benchmarks.
$\dagger$ denotes uniform allocation.
}
\label{tab:app_recent_benchmarks}

\resizebox{0.76\textwidth}{!}{%
\renewcommand{\arraystretch}{1.08}
\setlength{\tabcolsep}{5pt}
\begin{tabular}{ccccccccc}
\toprule
Model & Method & CR &
BBH & GPQA & IFEval & MATH-Hard & MMLU-Pro & MuSR \\
\midrule

\multirow[c]{6}{*}{Qwen3-0.6B}
& MORS$^\dagger$
& \multirow[c]{2}{*}{0.2}
& 30.12 & 26.26 & 18.24 & 1.13 & 12.72 & 33.47 \\
& MORS
&
& 30.08 & 27.01 & 0.66 & 0.15 & 12.16 & 33.73 \\
\cmidrule(lr){2-9}

& MORS$^\dagger$
& \multirow[c]{2}{*}{0.3}
& 30.60 & 25.59 & 11.07 & 0.00 & 11.25 & 34.92 \\
& MORS
&
& 29.51 & 25.92 & 14.82 & 0.83 & 11.06 & 34.52 \\
\cmidrule(lr){2-9}

& MORS$^\dagger$
& \multirow[c]{2}{*}{0.4}
& 29.09 & 24.24 & 17.26 & 0.00 & 11.35 & 34.79 \\
& MORS
&
& 29.06 & 26.01 & 17.39 & 0.45 & 11.20 & 34.13 \\

\midrule

\multirow[c]{6}{*}{Qwen3-8B}
& MORS$^\dagger$
& \multirow[c]{2}{*}{0.2}
& 31.31 & 27.18 & 36.22 & 4.46 & 14.05 & 40.74 \\
& MORS
&
& 29.58 & 28.69 & 40.35 & 8.31 & 11.90 & 41.80 \\
\cmidrule(lr){2-9}

& MORS$^\dagger$
& \multirow[c]{2}{*}{0.3}
& 34.58 & 26.01 & 24.46 & 1.66 & 21.09 & 40.74 \\
& MORS
&
& 33.78 & 27.01 & 28.50 & 2.64 & 16.76 & 41.40 \\
\cmidrule(lr){2-9}

& MORS$^\dagger$
& \multirow[c]{2}{*}{0.4}
& 36.63 & 25.25 & 17.52 & 1.13 & 18.62 & 36.51 \\
& MORS
&
& 44.84 & 24.83 & 19.18 & 1.51 & 26.70 & 38.76 \\

\bottomrule
\end{tabular}%
}
\end{table*}

The effect of dynamic allocation varies across individual downstream tasks.
This is expected because the allocator optimizes a local loss proxy estimated
on general-domain calibration data rather than task-specific evaluation
metrics. Consequently, a lower calibration loss does not necessarily imply
improvement on every downstream capability.

\subsection{Detailed LEMS-Style Comparison}
\label{app:lems_detailed}

Tables~\ref{tab:app_lems_mistral}--\ref{tab:app_lems_qwen} expand the
LEMS-style comparison from Table~\ref{tab:main_lems}. Following
LEMS~\citep{thoma2026lems}, we report WikiText-2, C4, and Penn Treebank
perplexity together with OpenBookQA~\citep{mihaylov2018openbookqa},
ARC-Easy, ARC-Challenge, WinoGrande~\citep{sakaguchi2020winogrande},
HellaSwag, and PIQA accuracy. Non-MORS baseline values are taken from the
detailed LEMS evaluation. Their retained fractions of $0.8$ and $0.6$ are
written here as compression ratios $0.2$ and $0.4$, respectively.
MORS$^\dagger$ uses uniform allocation, while MORS uses the proposed dynamic
allocator.

\begin{table*}[t]
\centering
\caption{Detailed LEMS-style evaluation on Mistral-7B.
Accuracy metrics are reported in percent.}
\label{tab:app_lems_mistral}
\scriptsize
\setlength{\tabcolsep}{3.0pt}
\renewcommand{\arraystretch}{1.04}
\begin{tabular}{l c rrr rrrrrr r}
\toprule
& & \multicolumn{3}{c}{Perplexity $\downarrow$}
& \multicolumn{6}{c}{Accuracy $\uparrow$} & \\
\cmidrule(lr){3-5}\cmidrule(lr){6-11}
Method & CR & Wiki & C4 & PTB &
OpenB. & ARC-e & ARC-c & WinoG. & HellaS. & PIQA &
Avg.$\uparrow$ \\
\midrule
Original & -- &
5.25 & 8.10 & 27.72 & 35.00 & 80.00 & 51.00 & 75.00 & 62.00 & 81.00 & 63.96 \\
\midrule
Uniform & 0.2 &
7.14 & 19.43 & 64.84 & 26.00 & 70.00 & 36.00 & 69.00 & 43.00 & 70.00 & 52.35 \\
SVD-LLM V2 & 0.2 &
7.13 & 19.35 & 64.84 & 27.00 & 70.00 & 37.00 & 69.00 & 43.00 & 70.00 & 52.68 \\
ARS & 0.2 &
7.26 & 11.74 & 47.71 & 28.00 & 71.00 & 38.00 & 68.00 & 48.00 & 75.00 & 54.58 \\
LEMS & 0.2 &
5.98 & 11.24 & 37.09 & 34.00 & 76.00 & 41.00 & 69.00 & 50.00 & 77.00 & 57.67 \\
MORS$^\dagger$ & 0.2 &
5.94 & 10.75 & 40.57 & 29.00 & 75.84 & 41.30 & 71.27 & 52.32 & 77.31 & 57.84 \\
MORS & 0.2 &
\textbf{5.67} & \textbf{9.49} & \textbf{32.60} &
29.80 & 78.91 & 45.48 & 70.80 & 56.52 & 79.38 & \textbf{60.15} \\
\midrule
Uniform & 0.4 &
14.38 & 72.05 & 208.48 & 19.00 & 47.00 & 21.00 & 57.00 & 32.00 & 59.00 & 39.10 \\
SVD-LLM V2 & 0.4 &
14.90 & 73.18 & 209.30 & 19.00 & 47.00 & 21.00 & 58.00 & 32.00 & 59.00 & 39.29 \\
ARS & 0.4 &
19.43 & 37.09 & 166.87 & 19.00 & 49.00 & 23.00 & 57.00 & 34.00 & 64.00 & 40.83 \\
LEMS & 0.4 &
10.58 & 34.37 & 124.00 & 22.00 & 59.00 & 28.00 & 62.00 & 36.00 & 66.00 & 45.60 \\
MORS$^\dagger$ & 0.4 &
9.20 & 31.11 & 102.00 & 20.00 & 60.14 & 26.37 & 62.12 & 35.78 & 65.61 & 45.00 \\
MORS & 0.4 &
\textbf{8.24} & \textbf{23.12} & \textbf{79.44} &
22.20 & 67.85 & 32.08 & 59.83 & 39.82 & 68.72 & \textbf{48.42} \\
\bottomrule
\end{tabular}
\end{table*}

\begin{table*}[t]
\centering
\caption{Detailed LEMS-style evaluation on Llama3-8B.
Accuracy metrics are reported in percent.}
\label{tab:app_lems_llama}
\scriptsize
\setlength{\tabcolsep}{3.0pt}
\renewcommand{\arraystretch}{1.04}
\begin{tabular}{l c rrr rrrrrr r}
\toprule
& & \multicolumn{3}{c}{Perplexity $\downarrow$}
& \multicolumn{6}{c}{Accuracy $\uparrow$} & \\
\cmidrule(lr){3-5}\cmidrule(lr){6-11}
Method & CR & Wiki & C4 & PTB &
OpenB. & ARC-e & ARC-c & WinoG. & HellaS. & PIQA &
Avg.$\uparrow$ \\
\midrule
Original & -- &
6.14 & 9.47 & 9.90 & 34.00 & 81.00 & 52.00 & 74.00 & 61.00 & 79.00 & 63.33 \\
\midrule
Uniform & 0.2 &
11.44 & 52.00 & 80.06 & 24.00 & 61.00 & 31.00 & 64.00 & 38.00 & 68.00 & 47.69 \\
SVD-LLM V2 & 0.2 &
11.40 & 52.00 & 80.38 & 24.00 & 62.00 & 30.00 & 64.00 & 38.00 & 68.00 & 47.70 \\
ARS & 0.2 &
11.81 & 20.44 & 28.83 & 28.00 & 71.00 & 39.00 & 68.00 & 47.00 & 72.00 & 54.31 \\
LEMS & 0.2 &
8.16 & 17.52 & 22.80 & 32.00 & 74.00 & 39.00 & 69.00 & 48.00 & 75.00 & 55.99 \\
MORS$^\dagger$ & 0.2 &
8.12 & 18.87 & 20.72 & 29.60 & 74.16 & 40.44 & 70.17 & 50.91 & 75.35 & 56.78 \\
MORS & 0.2 &
\textbf{7.22} & \textbf{14.93} & \textbf{14.02} &
31.80 & 77.74 & 44.88 & 71.90 & 54.55 & 78.02 & \textbf{59.81} \\
\midrule
Uniform & 0.4 &
48.56 & 475.36 & 1312.50 & 16.00 & 33.00 & 20.00 & 54.00 & 28.00 & 55.00 & 34.39 \\
SVD-LLM V2 & 0.4 &
47.53 & 467.99 & 1242.65 & 16.00 & 33.00 & 19.00 & 54.00 & 28.00 & 56.00 & 34.43 \\
ARS & 0.4 &
28.77 & 56.55 & 112.03 & 19.00 & 50.00 & 22.00 & 55.00 & 33.00 & 64.00 & 40.57 \\
LEMS & 0.4 &
17.86 & 81.01 & 201.28 & 21.00 & 51.00 & 26.00 & 62.00 & 35.00 & 64.00 & 43.09 \\
MORS$^\dagger$ & 0.4 &
16.39 & 95.82 & 139.42 & 19.80 & 49.66 & 22.18 & 57.62 & 33.71 & 62.30 & 40.88 \\
MORS & 0.4 &
\textbf{11.09} & \textbf{43.19} & \textbf{65.86} &
25.20 & 65.95 & 30.20 & 61.09 & 39.91 & 70.29 & \textbf{48.78} \\
\bottomrule
\end{tabular}
\end{table*}

\begin{table*}[t]
\centering
\caption{Detailed LEMS-style evaluation on Qwen3-8B.
Accuracy metrics are reported in percent.}
\label{tab:app_lems_qwen}
\scriptsize
\setlength{\tabcolsep}{3.0pt}
\renewcommand{\arraystretch}{1.04}
\begin{tabular}{l c rrr rrrrrr r}
\toprule
& & \multicolumn{3}{c}{Perplexity $\downarrow$}
& \multicolumn{6}{c}{Accuracy $\uparrow$} & \\
\cmidrule(lr){3-5}\cmidrule(lr){6-11}
Method & CR & Wiki & C4 & PTB &
OpenB. & ARC-e & ARC-c & WinoG. & HellaS. & PIQA &
Avg.$\uparrow$ \\
\midrule
Original & -- &
9.71 & 15.52 & 15.43 & 31.00 & 84.00 & 56.00 & 68.00 & 57.00 & 77.00 & 62.04 \\
\midrule
Uniform & 0.2 &
12.52 & 31.85 & 47.25 & 30.00 & 71.00 & 42.00 & 65.00 & 44.00 & 69.00 & 53.56 \\
SVD-LLM V2 & 0.2 &
12.52 & 31.72 & 47.44 & 30.00 & 70.00 & 42.00 & 64.00 & 44.00 & 69.00 & 53.36 \\
ARS & 0.2 &
11.58 & 22.41 & 25.05 & 27.00 & 77.00 & 46.00 & 65.00 & 45.00 & 74.00 & 55.66 \\
LEMS & 0.2 &
\textbf{10.38} & \textbf{18.32} & \textbf{18.32} &
30.00 & 80.00 & 51.00 & 68.00 & 51.00 & 76.00 & 59.28 \\
MORS$^\dagger$ & 0.2 &
11.09 & 21.72 & 23.85 & 28.80 & 76.52 & 47.95 & 65.90 & 49.30 & 73.39 & 56.98 \\
MORS & 0.2 &
10.75 & 19.47 & 19.17 &
31.00 & 81.86 & 52.82 & 67.40 & 51.67 & 74.27 & \textbf{59.84} \\
\midrule
Uniform & 0.4 &
21.68 & 101.61 & 195.85 & 19.00 & 43.00 & 24.00 & 59.00 & 33.00 & 61.00 & 39.63 \\
SVD-LLM V2 & 0.4 &
21.42 & 96.95 & 189.82 & 19.00 & 43.00 & 23.00 & 59.00 & 33.00 & 61.00 & 39.74 \\
ARS & 0.4 &
29.51 & 83.91 & 161.10 & 18.00 & 50.00 & 23.00 & 58.00 & 32.00 & 63.00 & 40.72 \\
LEMS & 0.4 &
15.70 & 57.22 & 120.66 & 23.00 & 60.00 & 29.00 & 60.00 & 35.00 & 66.00 & 45.51 \\
MORS$^\dagger$ & 0.4 &
15.16 & 54.60 & 87.25 & 22.40 & 52.53 & 28.75 & 62.19 & 36.77 & 64.64 & 44.55 \\
MORS & 0.4 &
\textbf{14.47} & \textbf{38.72} & \textbf{65.86} &
28.20 & 71.13 & 40.87 & 64.48 & 40.97 & 68.17 & \textbf{52.30} \\
\bottomrule
\end{tabular}
\end{table*}

Across all three models, the detailed task-level results follow the aggregate
trend in the main paper. At CR $=0.4$, the MORS allocator produces the
largest gains, while at CR $=0.2$ Qwen3-8B illustrates that perplexity and
downstream accuracy need not induce the same ordering: LEMS has slightly
lower perplexity, whereas MORS has the higher six-task average accuracy.

\subsection{Comparison with Contemporary SVD-Based Methods}
\label{app:recent_svd}

Recent work has independently explored loss- and sensitivity-aware SVD
compression. Table~\ref{tab:app_recent_svd} provides a complementary
cross-paper comparison with Swift-SVD~\citep{qi2026swiftsvd},
ZS-SVD~\citep{abbasi2026zerosum}, and
LACE-SVD~\citep{liu2026lacesvd} on Llama-7B.
Unlike the controlled comparisons above, calibration and evaluation details
are not fully matched across these methods. Baseline values follow the
corresponding publicly reported results, whereas MORS is calibrated using
256 WikiText sequences of length 1024. Metrics not reported by a baseline
are shown as ``--''.

\begin{table*}[t]
\centering
\caption{
Comparison with contemporary SVD-based compression methods on Llama-7B.
The uncompressed model is included as reference. Accuracy metrics are reported
in percent, and Avg. is the unweighted mean over the six downstream tasks.
Protocols are not fully matched across methods, so this table is intended as
complementary cross-paper evidence rather than a controlled head-to-head
comparison. ``--'' denotes an unreported metric.
}
\label{tab:app_recent_svd}

\resizebox{0.84\textwidth}{!}{%
\renewcommand{\arraystretch}{1.08}
\setlength{\tabcolsep}{4.5pt}
\begin{tabular}{ccccccccccc}
\toprule
& &
\multicolumn{2}{c}{Perplexity $\downarrow$} &
\multicolumn{6}{c}{Accuracy $\uparrow$} &
\\
\cmidrule(lr){3-4}
\cmidrule(lr){5-10}
Method & CR &
WikiText & C4 &
OpenBook & ARC-e & WinoG. & HellaS. & ARC-c & PIQA &
Avg.$\uparrow$ \\
\midrule

Original
& --
& 5.67
& 7.33
& 34.60
& 75.38
& 69.46
& 56.95
& 41.98
& 78.78
& 59.52 \\

\midrule

Swift-SVD (dynamic)
& \multirow[c]{4}{*}{0.2}
& 7.84
& 11.15
& 27.00
& 65.00
& 68.00
& 48.00
& --
& 73.00
& -- \\
ZS-SVD
&
& 6.74
& 10.74
& 31.00
& 70.00
& 68.00
& 49.00
& 37.00
& 74.00
& 54.83 \\
LACE-SVD
&
& 7.39
& 10.99
& 26.00
& 62.00
& 66.00
& 45.00
& 33.00
& 71.00
& 50.50 \\
MORS
&
& \textbf{6.27}
& \textbf{8.91}
& 30.00
& 71.46
& 70.17
& 52.17
& 36.60
& 75.68
& \textbf{56.01} \\

\midrule

Swift-SVD (dynamic)
& \multirow[c]{4}{*}{0.4}
& 13.29
& 21.92
& 23.00
& 51.00
& 62.00
& 38.00
& --
& 67.00
& -- \\
ZS-SVD
&
& 11.44
& 34.13
& 23.00
& 52.00
& 62.00
& 35.00
& 26.00
& 64.00
& 43.67 \\
LACE-SVD
&
& 12.00
& 21.30
& 23.00
& 50.00
& 60.00
& 35.00
& 26.00
& 62.00
& 42.67 \\
MORS
&
& \textbf{9.34}
& \textbf{19.17}
& 25.00
& 57.41
& 60.77
& 38.42
& 27.05
& 65.83
& \textbf{45.75} \\

\midrule

Swift-SVD (dynamic)
& \multirow[c]{4}{*}{0.6}
& 62.32
& 137.77
& 16.00
& 30.00
& 53.00
& 28.00
& --
& 57.00
& -- \\
ZS-SVD
&
& 45.17
& 212.57
& 15.00
& 31.00
& 54.00
& 28.00
& 21.00
& 55.00
& 34.00 \\
LACE-SVD
&
& \textbf{32.57}
& \textbf{72.15}
& 16.00
& 32.00
& 52.00
& 29.00
& 23.00
& 55.00
& \textbf{34.50} \\
MORS
&
& 50.50
& 184.70
& 13.80
& 32.32
& 52.01
& 27.81
& 18.52
& 55.01
& 33.24 \\

\bottomrule
\end{tabular}%
}
\end{table*}

At moderate compression, MORS is competitive with the recent SVD-based
methods across both perplexity and downstream accuracy. At CR $=0.6$, the
relative ordering becomes less consistent, which is compatible with the
expected limitations of a projection-wise local loss approximation under
severe perturbations. Because the protocols are not fully matched, we use
this table only as complementary evidence and rely on the controlled
comparisons above for direct conclusions.

\subsection{Detailed Dynamic Allocation Results}
\label{app:dynamic_alloc_full}

Table~\ref{tab:app_dynamic_alloc_full} expands the allocation ablation from
Table~\ref{tab:main_alloc_ablation} to the complete downstream evaluation
suite and all three compression ratios. The local MORS factorization is fixed
throughout; only the model-wide allocation rule is varied. All methods use the
same global storage budget and 256 WikiText-2 calibration sequences of length
2048.

\begin{table*}[t]
\centering
\caption{
Detailed comparison of allocation strategies for MORS on Qwen3-0.6B.
All methods use the same local MORS factorization and differ only in
model-wide allocation. Accuracy metrics are reported in percent.
Best compressed results within each compression ratio are shown in
\textbf{bold}.
}
\label{tab:app_dynamic_alloc_full}
\resizebox{0.84\textwidth}{!}{%
\setlength{\tabcolsep}{2.8pt}
\renewcommand{\arraystretch}{1.05}

\resizebox{\textwidth}{!}{%
\begin{tabular}{l c ccccccccc cc}
\toprule
\multirow{2}{*}{Allocation}
& \multirow{2}{*}{CR}
& \multicolumn{9}{c}{Accuracy $\uparrow$}
& \multicolumn{2}{c}{Perplexity $\downarrow$}
\\
\cmidrule(lr){3-11}
\cmidrule(lr){12-13}

&
& PIQA
& Hella.
& LAMB.
& ARC-e
& ARC-c
& SciQ
& RACE
& MMLU
& Avg.
& Wiki.
& LAMB.
\\
\midrule

Dense
& --
& 67.46
& 47.37
& 40.03
& 55.56
& 34.30
& 83.50
& 33.68
& 40.22
& 50.27
& 26.14
& 24.76
\\

\midrule

Uniform
& \multirow[c]{5}{*}{0.2}
& 58.43
& 38.99
& 20.30
& 38.09
& 26.54
& 63.20
& 31.67
& 25.97
& 37.90
& 565.77
& 338.89
\\

LEMS
&
& \textbf{63.55}
& 40.66
& 28.22
& \textbf{45.79}
& 29.18
& 71.10
& 31.39
& 25.15
& 41.88
& \textbf{37.18}
& 77.24
\\

LASER
&
& 63.00
& 41.87
& 31.92
& 43.81
& 28.33
& 73.80
& 32.63
& 26.89
& 42.78
& 41.93
& 60.00
\\

COMPOT
&
& 60.61
& 40.52
& 26.86
& 44.11
& 28.58
& 68.00
& 30.91
& 27.96
& 40.94
& 46.54
& 99.58
\\

MORS
&
& 63.28
& \textbf{42.13}
& \textbf{37.43}
& 44.19
& \textbf{29.95}
& \textbf{78.80}
& \textbf{33.21}
& \textbf{30.12}
& \textbf{44.89}
& 39.57
& \textbf{39.51}
\\

\midrule

Uniform
& \multirow[c]{5}{*}{0.3}
& 55.82
& 33.89
& 14.36
& 32.11
& 23.29
& 56.10
& 28.52
& 26.17
& 33.78
& 1226.25
& 1392.35
\\

LEMS
&
& 59.68
& 36.90
& 23.93
& 37.92
& 25.68
& 55.50
& 28.52
& 23.35
& 36.44
& \textbf{47.75}
& 187.13
\\

LASER
&
& 60.12
& 38.40
& 28.04
& 38.01
& \textbf{27.65}
& 63.80
& 29.67
& 24.29
& 38.75
& 57.27
& 145.79
\\

COMPOT
&
& 58.38
& 36.63
& 23.04
& 36.95
& 25.17
& 54.80
& 30.14
& 23.94
& 36.13
& 116.44
& 259.63
\\

MORS
&
& \textbf{60.88}
& \textbf{38.45}
& \textbf{36.00}
& \textbf{38.89}
& 26.88
& \textbf{69.00}
& \textbf{31.20}
& \textbf{26.68}
& \textbf{41.00}
& 54.31
& \textbf{69.10}
\\

\midrule

Uniform
& \multirow[c]{5}{*}{0.4}
& 53.48
& 30.84
& 7.55
& 28.75
& 23.72
& 48.00
& 27.75
& \textbf{25.09}
& 30.65
& 10270.21
& 23410.78
\\

LEMS
&
& 57.24
& 34.11
& 19.10
& 34.18
& 23.04
& 47.50
& 29.00
& 23.06
& 33.40
& \textbf{66.38}
& 436.76
\\

LASER
&
& 58.22
& 34.44
& 22.72
& 35.94
& \textbf{25.09}
& 60.90
& \textbf{30.33}
& 22.90
& 36.32
& 85.29
& 603.17
\\

COMPOT
&
& 56.20
& 33.12
& 14.69
& 31.61
& 23.04
& 54.00
& 29.57
& 24.60
& 33.35
& 2709.40
& 2352.68
\\

MORS
&
& \textbf{58.49}
& \textbf{35.08}
& \textbf{29.13}
& \textbf{38.13}
& 23.98
& \textbf{63.00}
& 28.61
& 24.43
& \textbf{37.61}
& 80.92
& \textbf{239.24}
\\

\bottomrule
\end{tabular}%
}
}
\end{table*}

\subsection{Additional Modalities}
\label{app:additional_modalities}

We additionally evaluate whether the same factorization transfers beyond
decoder-only text models.

\subsubsection{Speech Recognition}
\label{app:speech_results}
For ASR task extension, we utilize NVIDIA Parakeet-CTC0.6b model based on the FastConformer~\citep{rekesh2023fast}. We compress the self-attention and feed-forward
linear projections in all 24 FastConformer encoder blocks, leaving
the convolutional modules and CTC output head unchanged. We use
256 samples from the LibriSpeech~\citep{panayotov2015librispeech} clean validation split for calibration.
Table~\ref{tab:app_parakeet} reports word error rate (WER) on LibriSpeech
test-clean and test-other using greedy CTC decoding.

\begin{table}[t]
\centering
\caption{WER results for Parakeet-CTC-0.6B on LibriSpeech test-clean and test-other at different compression ratios (CR). $^\dagger$ denotes uniform allocation.}
\label{tab:app_parakeet}
\resizebox{0.7\textwidth}{!}{%
\renewcommand{\arraystretch}{1.08}
\begin{tabular}{lccc}
\toprule
\textbf{Methods} &
\textbf{CR} &
\shortstack{\textbf{WER} \\ \textbf{(LibriSpeech test-clean)}} &
\shortstack{\textbf{WER} \\ \textbf{(LibriSpeech test-other)}} \\
\midrule

\textbf{Parakeet 0.6B CTC} & --  & 1.929 & 3.855 \\
\midrule

SVD-LLM          & \multirow[c]{6}{*}{0.2}  & 2.374          & 4.791          \\
KFAC-SVD         &                          & 2.431          & 5.038          \\
COMPOT$^\dagger$ &                          & 2.121          & 4.239          \\
COMPOT           &                          & 2.060          & 4.127          \\
MORS$^\dagger$   &                          & 2.075          & 4.239          \\
MORS             &                          & \textbf{1.932} & \textbf{3.926} \\
\midrule

SVD-LLM          & \multirow[c]{6}{*}{0.3} & 2.851          & 5.777          \\
KFAC-SVD         &                         & 3.161          & 6.349          \\
COMPOT$^\dagger$ &                         & 2.326          & 4.648          \\
COMPOT           &                         & 2.176          & 4.407          \\
MORS             &                         & 2.320          & 4.736          \\
MORS$^\dagger$   &                         & \textbf{2.012} & \textbf{4.048} \\
\midrule

SVD-LLM          & \multirow[c]{6}{*}{0.4} & 3.831          & 7.619          \\
KFAC-SVD         &                         & 4.690          & 9.285          \\
COMPOT$^\dagger$ &                         & 2.720          & 5.565          \\
COMPOT           &                         & 2.503          & 5.103          \\
MORS             &                         & 2.960          & 6.026          \\
MORS$^\dagger$   &                         & \textbf{2.242} & \textbf{4.501} \\
\bottomrule
\end{tabular}
}
\end{table}



\subsubsection{Vision--Language Models}
\label{app:vision_results}

For Qwen3-VL-8B-Instruct~\citep{bai2025qwen3vl}, we compress the language
module following the same factorization pipeline and use 256
MathVerse~\citep{zhang2024mathverse} samples for calibration.
Table~\ref{tab:app_qwen_vl} reports MMMU~\citep{yue2024mmmu},
OCRBench~\citep{liu2024ocrbench},
RealWorldQA~\citep{xai2024realworldqa}, and
MMStar~\citep{chen2024mmstar}.


\begin{table*}[t]
    \centering
    \caption{Comparison of Qwen3-VL-8B Instruct across multiple compression settings on four multimodal benchmarks: MMMU, OCRBench, RealWorldQA, and MMStar. The original uncompressed model is reported as a reference, while the strongest result among the compressed variants is indicated in \textbf{bold}. Note that $^\dagger$ means uniform allocation.}
    \label{tab:app_qwen_vl}
    \resizebox{0.8 \textwidth}{!}{%
    \renewcommand{\arraystretch}{1.1}
    \begin{tabular}{lccccc:c}
        \hline
        Method                 & CR                   & MMMU val $\uparrow$ & OCRBench $\uparrow$ & RealWorldQA $\uparrow$ & MMStar $\uparrow$ & Average $\uparrow$ \\ \hline
        Qwen3-VL-8B Instruct   & --                   & 0.5256          & 0.8259            & 0.6967            & 0.6315            & 0.6699 \\ \hdashline
        SVD-LLM                & \multirow{5}{*}{0.2} & 0.4022	        & 0.6800	        & 0.6601	        & 0.5102            & 0.5631\\
        KFAC-SVD               &                      & 0.3878	        & 0.7370	        & 0.6431	        & 0.5021	        & 0.5675 \\
        COMPOT$^\dagger$       &                      & 0.4867	        & 0.7540	        & 0.6601	        & 0.5693	        & 0.6175 \\
        COMPOT                 &                      & 0.4900	        & 0.7620	        & 0.6784	        & 0.5739	        & 0.6261 \\
        MORS$^\dagger$         &                      & 0.4644	        & 0.7980	        & 0.6719	        & 0.5663	        & 0.6252 \\
        MORS                   &                      & \textbf{0.5044}	& \textbf{0.8050}	& \textbf{0.6797}	& \textbf{0.6071}	& \textbf{0.6491} \\ \hline
        SVD-LLM                & \multirow{5}{*}{0.3} & 0.3189	        & 0.5940	        & 0.5817	        & 0.4336	        & 0.4821 \\
        KFAC-SVD               &                      & 0.3178	        & 0.6900	        & 0.5739	        & 0.4696	        & 0.5128 \\
        COMPOT$^\dagger$       &                      & 0.4333	        & 0.7120	        & \textbf{0.6693}	& 0.5422	        & 0.5892 \\
        COMPOT                 &                      & 0.4433	        & 0.7440	        & 0.6654	        & 0.5625	        & 0.6038 \\ 
        MORS$^\dagger$         &                      & 0.3989	        & \textbf{0.7580}	& 0.6261	        & 0.5407	        & 0.5809 \\
        MORS                   &                      & \textbf{0.4967}	& \textbf{0.7580}	& 0.6641	        & \textbf{0.5861}	& \textbf{0.6262} \\ \hline
        SVD-LLM                & \multirow{5}{*}{0.4} & 0.2833	        & 0.4060	        & 0.4562	        & 0.3482	        & 0.3734 \\
        KFAC-SVD               &                      & 0.2778	        & 0.5330	        & 0.4784	        & 0.3521	        & 0.4103 \\
        COMPOT$^\dagger$       &                      & 0.3389	        & 0.6130	        & 0.6026	        & 0.4363	        & 0.4977 \\
        COMPOT                 &                      & 0.3389	        & 0.6160	        & \textbf{0.6392}	& 0.4843	        & 0.5196 \\
        MORS$^\dagger$         &                      & 0.3233	        & \textbf{0.6740}	& 0.5869	        & 0.4841	        & 0.5171 \\
        MORS                   &                      & \textbf{0.4311}	& 0.6260	        & 0.6170	        & \textbf{0.5408}	& \textbf{0.5537} \\ \hline
    \end{tabular}
    }
\end{table*}

\end{document}